\documentclass{article} %
\usepackage{iclr2027_conference,times}   %

\usepackage{amsmath,amsfonts,bm}

\def\eqref#1{equation~\ref{#1}}
\def\Eqref#1{Equation~\ref{#1}}

\def\1{\bm{1}}

\DeclareMathAlphabet{\mathsfit}{\encodingdefault}{\sfdefault}{m}{sl}
\SetMathAlphabet{\mathsfit}{bold}{\encodingdefault}{\sfdefault}{bx}{n}

\usepackage{hyperref}
\usepackage{url}

\usepackage{amsmath,amssymb,amsthm,bm}
\usepackage{algorithm,algorithmic}
\usepackage{siunitx}

\usepackage{booktabs,graphicx,array,multirow,hhline}
\usepackage{xcolor,colortbl,xfp}
\usepackage{cleveref}
\usepackage{nicematrix}
\usepackage{caption}
\usepackage{xcolor}
\usepackage{colortbl}
\usepackage{xcolor}

\newcommand{\revsection}[3]{\section{#2}\label{#3}}      %
\newcommand{\revsec}[3]{\subsection{#2}\label{#3}}
\crefname{proposition}{proposition}{propositions}
\Crefname{proposition}{Proposition}{Propositions}

\definecolor{skyblue}{RGB}{135,206,235}

\graphicspath{{figures/}}

\newtheorem{theorem}{Theorem}[section]
\newtheorem{proposition}[theorem]{Proposition}

\theoremstyle{definition}

\newcommand{\failure}{\mathsf{failure}}

\newcommand{\roundnum}[1]{%
  \num[
    round-mode=places,
    round-precision=0
  ]{#1}%
}

\newcommand{\result}[2]{%
  \roundnum{#1}\,
  {\scriptsize $\pm$\,\roundnum{#2}}%
}

\title{Noise-Space Safety Corrector for\protect\\Vision-Language-Action Models}

\makeatletter
\renewcommand\@fnsymbol[1]{\ensuremath{%
  \ifcase#1\or 1\or 2\or 3\or 4\or 5\or 6\or 7%
  \else\@ctrerr\fi}}
\makeatother

\author{%
  \textbf{Dohyun Kim}\textnormal{\textsuperscript{1},}
  \textbf{Kyungyoon Jung}\textnormal{\textsuperscript{1},}
  \textbf{Hyeongyu Kang}\textnormal{\textsuperscript{1},}
  \textbf{Taeyoung Yun}\textnormal{\textsuperscript{1},}
  \textbf{Jaewoo Lee}\textnormal{\textsuperscript{1,2},} \\
  \textbf{Jeongmin Park}\textnormal{\textsuperscript{1},}
  \textbf{Kyuil Sim}\textnormal{\textsuperscript{1},}
  \textbf{Woocheol Shin}\textnormal{\textsuperscript{1},}
  \textbf{Jinkyoo Park}\textnormal{\textsuperscript{1,3}} \\
  \textnormal{%
    \textsuperscript{1}KAIST,
    \textsuperscript{2}MongooseAI,
    \textsuperscript{3}Omelet
  } \\
  \textnormal{\texttt{\{\href{mailto:dyun0317@kaist.ac.kr}{dyun0317}, \href{mailto:juliecandoit98@kaist.ac.kr}{juliecandoit98}, \href{mailto:khg2000v@kaist.ac.kr}{khg2000v}, \href{mailto:99yty@kaist.ac.kr}{99yty}, \href{mailto:jaewoo@kaist.ac.kr}{jaewoo}\}@kaist.ac.kr}} \\
  \textnormal{\texttt{\{\href{mailto:pjmin831@kaist.ac.kr}{pjmin831}, \href{mailto:kyuil.sim@kaist.ac.kr}{kyuil.sim}, \href{mailto:woofe@kaist.ac.kr}{woofe}, \href{mailto:jinkyoo.park@kaist.ac.kr}{jinkyoo.park}\}@kaist.ac.kr}}
}

\iclrfinalcopy %

\begin{document}

\maketitle
\lhead{Preprint. Under review.}

\begin{abstract}
Vision-Language-Action (VLA) models have demonstrated strong generalization capabilities across diverse robotic manipulation tasks. However, physical deployment of these models requires satisfying safety constraints while retaining task performance. 
Existing approaches enforce safety by correcting actions during sampling or projecting them after generation. Although these approaches produce safe actions, they either ignore chunk level dependencies within action sequences or push actions away from the learned behavior of the pretrained policy, thereby degrading task performance.
To address these limitations, we propose Noise Safe Corrector (NSC), a test-time safety filter that corrects the noise of a pretrained VLA policy. 
As the transformation from the noise to the action chunk is deterministic, we can optimize the noise to enforce safety constraints while taking chunk level dependencies into account and staying close to the learned behavior of the policy. To enforce safety constraints, we use a control barrier function (CBF) formulated in noise space and iteratively solve a quadratic program (QP), which has a closed-form solution. We further prove that NSC obtains a safe action chunk within a finite number of iterations under mild assumptions.
Experiments across three simulation environments and real-world robotic tasks show that NSC outperforms baselines in terms of task success rate while satisfying safety constraints.

\end{abstract}

\section{Introduction}
\label{sec:introduction}

Vision-Language-Action (VLA) models have demonstrated remarkable capabilities in instruction following, dexterous manipulation, and long-horizon task execution (\citealp{brohan2023rt},\citealp{kim2024openvla}, \citealp{black2024pi_0}, \citealp{bjorck2025gr00t}).
However, deploying these models in the real world requires careful consideration of safety. For example, humans or obstacles may unexpectedly appear in the path of the robot, and a collision can lead to severe injury or hardware damage. Therefore, a deployed VLA model must not only follow the instruction but also satisfy safety constraints. While a naive way to enforce safety is to directly fine-tune VLA models with safety objectives \citep{zhang2026safevla}, it requires expensive retraining and typically handles safety as a soft constraint, which prevents formal safety guarantees.

A promising alternative is to use test-time safety filters, which modify the actions generated by the pretrained policy during execution without retraining. In particular, we can incorporate control barrier function (CBF) to guarantee safety by projecting the original action onto the set of actions satisfying the CBF condition through a quadratic program (QP). Prior works apply these filters after action generation \citep{hu2025vlsa} or to intermediate actions of the generative process \citep{xiao2025safediffuser,yang2026safeflowmatcher}, improving safety while maintaining instruction-following capabilities.

Despite their success, we find that current approaches often fail to complete the task in environments that differ substantially from training. As these filters constrain each action independently and do not coordinate corrections across the action chunk, they fail to find a detour around obstacles that block the path. In addition, directly modifying actions pushes them away from the learned behavior of the pretrained policy, which degrades task performance. Therefore, safety filters for VLA policies should reason over the entire action chunk while staying within the learned behavior of the policy.

\begin{figure}
    \centering
    \includegraphics[width=1\linewidth]{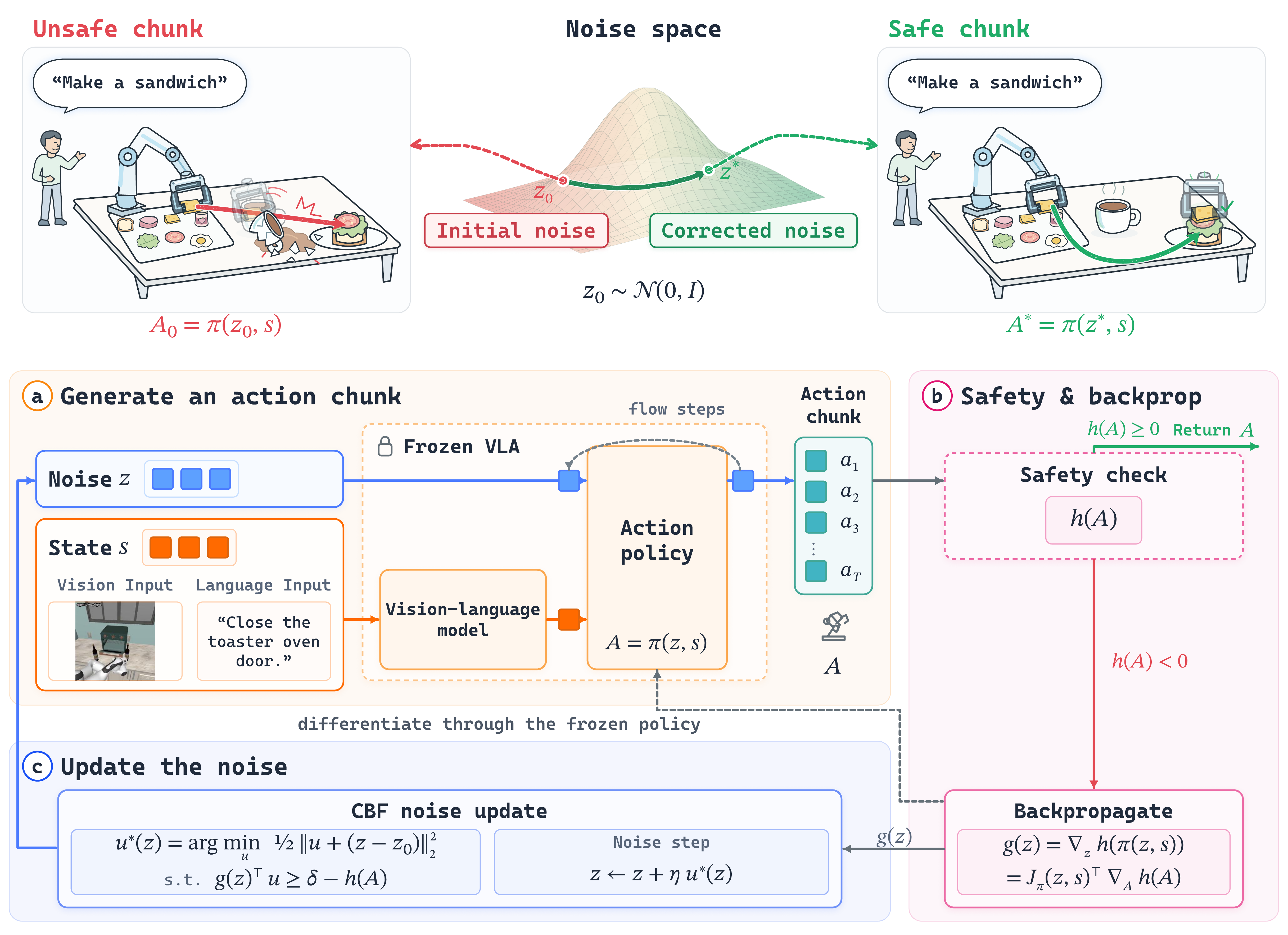}
    \vspace{-18pt}
    \caption{Overview of Noise Space Corrector (NSC). Our method iterates three stages to correct the action chunk in the noise space. First, it generates action chunk given a noise. Then, we evaluate safety and backpropagate gradient through the flow policy. Finally, we solve QP to update the noise.}
    \label{fig:overview}
\end{figure}

To address these challenges, we introduce Noise Safe Corrector (NSC), a test-time safety filter that corrects the entire action chunk simultaneously to guarantee safety. Our key idea is to correct the initial noise of the pretrained policy rather than the actions, as illustrated in \Cref{fig:overview}. Since a flow-based policy deterministically maps the noise to the action chunk, we can evaluate the safety of the whole chunk and correct it by modifying the noise. Specifically, NSC first \textbf{(a) generates} the action chunk from the initial noise, \textbf{(b) evaluates} safety and compute gradient, \textbf{(c) updates} the noise by solving a QP with a closed-form solution, and repeat the process. Since the final actions are always regenerated by the frozen policy, the actions corrected by NSC stay close to the learned behavior of the pretrained policy (Appendix~\ref{app:behavior}).

We first prove that our approach provides a finite-time guarantee on safety constraints under smoothness and gradient non-degeneracy assumptions. Then, we evaluate NSC on two benchmarks, SafeLIBERO~\citep{hu2025vlsa} and VLA-Arena~\citep{zhang2025vlaarena}, confirming that our method achieves better task success rate and safety violation rate compared to the baselines. We further propose evaluate NSC on SafeDetour, a new evaluation environment based on RoboCasa~\citep{nasiriany2024robocasa} that explicitly requires the robot to find a detour to complete the task. Finally, we conduct real-robot experiments in environments with obstacles and demonstrate that NSC outperforms the baselines in safe task completion.

\section{Related Works}
\label{sec:rel-works}

\paragraph{Vision Language Action Models.}
Vision-Language-Action (VLA) models have shown strong performance across diverse robotic manipulation tasks \citep{brohan2023rt, intelligence2025pi0.5, kim2024openvla}. Training on large-scale heterogeneous robot datasets together with vision-language data has improved generalization across tasks, objects, environments, and robot embodiments \citep{o2024open, reed2022generalist}. Recent VLA models further demonstrate capabilities in instruction following, dexterous manipulation, and long-horizon task execution \citep{black2024pi_0, bjorck2025gr00t, team2026xiaomi}. For real-world deployment, however, robot policies must satisfy both safety and task completion for real-world deployment. Without consideration of safety, the policies are vulnerable to failures such as collisions with unseen obstacles Safety requires the system to remain within a prescribed safe set during execution \citep{ames2019cbf, alpern1985liveness}, but current VLA do not explicitly enforce these properties.

\paragraph{Safety Control.}
Safety control for VLA models aims to satisfy constraints while preserving task performance. Safe reinforcement learning (SafeRL) commonly optimizes task reward subject to bounds on expected cumulative safety costs \citep{achiam2017constrained, zhang2026safevla}. However, these approaches require additional policy training and data collection, and do not generally guarantee constraint satisfaction at every action step. Test-time safety filters impose constraints on pretrained VLA without additional policy training. Control barrier function \citep{ames2019cbf} provides a principled basis for safety filters by expressing safety requirements as constraints. Recent approaches apply CBF constraints to pretrained diffusion, flow-matching, and VLA policies, correcting actions or trajectories during or after sampling \citep{xiao2025safediffuser, yang2026safeflowmatcher, hu2025vlsa}. These methods enforce safety by projecting actions or sampling updates onto the feasible set defined by safety constraints. However, these methods can lead to deadlock by enforcing only single action-level safety or degrade task performance by directly projection the action from the policy.

\section{Preliminary}

\subsection{Flow Matching Action Policies}

Let $s\in\mathcal S$ denote the policy input, including visual
observations, language instructions, and robot states, where
$\mathcal S$ is the policy input space.
An action chunk consists of $T$ actions $a_t\in\mathbb R^n$,
where $n$ is the dimension of each action and $t=1,\ldots,T$.
We represent the chunk as the stacked vector
$A=(a_1^\top,\ldots,a_T^\top)^\top\in\mathbb R^{Tn}$.

A flow matching policy generates an action chunk from a noise
input $z\in\mathbb R^m$, where $m$ is the noise dimension.
It uses a conditional velocity field
$v_\theta(\cdot,\xi;s):\mathbb R^m\rightarrow\mathbb R^m$,
with parameters $\theta$ learned through a flow matching
objective.
Here $\xi\in[0,1]$ denotes the sampling time of the flow.

At inference, the policy samples
$z\sim\mathcal N(0,I_m)$, and evolves an intermediate sample
$X_\xi\in\mathbb R^m$ according to
\begin{equation}
    \frac{dX_\xi}{d\xi}
    = v_\theta(X_\xi,\xi;s),
    \qquad X_0=z.
    \label{eq:flow_policy_ode}
\end{equation}
We denote the complete mapping from the initial noise to the
action chunk, including any output transformation applied
to the final flow sample $X_1$, by
$\pi:\mathbb R^m\times\mathcal S\rightarrow\mathbb R^{Tn}$.
Thus, the generated action chunk is
\begin{equation}
    A=\pi(z,s).
    \label{eq:flow_policy_mapping}
\end{equation}
Appendix~\ref{app:flow_matching_policies} provides further details on flow matching policies.

\subsection{Control Barrier Functions}

Consider the control-affine system and safe set
\[
\dot x=f(x)+G(x)u,\qquad
\mathcal C=\{x\in\mathcal D\mid h(x)\geq0\},
\]
where $\mathcal{D} \subseteq \mathbb{R}^{d_x}$ is open, $x \in \mathcal{D}$ is the system state, $u \in \mathcal{U} \subseteq \mathbb{R}^{d_u}$ is the control input, $f$ and $G$ are locally Lipschitz, and $h \in C^1(\mathcal{D})$ defines the safe set $\mathcal{C}$.

The function $h$ is a control barrier function (CBF) if there exists a locally Lipschitz extended class-$\mathcal{K}$ function $\alpha$ such that
\begin{equation}
    \sup_{u \in \mathcal{U}}
    \nabla h(x)^\top
    \bigl(f(x) + G(x)u\bigr)
    \geq
    -\alpha\bigl(h(x)\bigr),
    \qquad
    \forall x \in \mathcal{D},
    \label{eq:cbf_general}
\end{equation}
where $\alpha$ is strictly increasing and satisfies $\alpha(0)=0$.

Under the condition $\nabla h(x) \neq 0$ on $\partial \mathcal{C}$, any locally Lipschitz feedback satisfying
\begin{equation}
    \nabla h(x)^\top
    \bigl(f(x) + G(x)u\bigr)
    +
    \alpha\bigl(h(x)\bigr)
    \geq 0
    \label{eq:cbf_constraint}
\end{equation}
renders $\mathcal{C}$ forward invariant ~\citep{ames2019cbf, ames2016control}.
Thus, a trajectory initialized in $\mathcal{C}$ remains in $\mathcal{C}$ for as long as the solution exists. If the closed-loop system is forward complete, the safety guarantee holds for all future time.

\paragraph{CBF Quadratic Programs.}
A quadratic program (QP) minimizes a quadratic objective subject to affine constraints. At a fixed state $x$, the CBF constraint is affine in $u$. For $\mathcal U=\mathbb R^{d_u}$, the CBF safety filter solves the following QP to find the control closest to a reference input $u_{\mathrm{ref}}(x)$ while satisfying the CBF constraint:
\begin{equation}
    \begin{aligned}
        u^\star(x)
        =\operatorname*{arg\,min}_{u\in\mathbb R^{d_u}}
        \quad &
        \frac12\left\|u-u_{\mathrm{ref}}(x)\right\|_2^2
        \\
        \text{s.t.}\quad &
        \nabla h(x)^\top\bigl(f(x)+G(x)u\bigr)
        +\alpha\bigl(h(x)\bigr)\geq0.
    \end{aligned}
    \label{eq:cbf_qp}
\end{equation}
With $G(x)^\top\nabla h(x)\neq0$,
the QP has the unique closed-form solution ~\citep{ames2016control}
\begin{equation}
    \begin{aligned}
        u^\star(x)
        &=u_{\mathrm{ref}}(x)
          +\frac{[-\psi(x)]_+}
                {\left\|G(x)^\top\nabla h(x)\right\|_2^2}
           G(x)^\top\nabla h(x),
    \end{aligned}
    \label{eq:cbf_closed_form}
\end{equation}
where $\psi(x) =\nabla h(x)^\top \bigl(f(x)+G(x)u_{\mathrm{ref}}(x)\bigr) +\alpha\bigl(h(x)\bigr)$, and $[v]_+=\max\{v,0\}$. If $\psi(x)\geq0$, then $u^\star(x)=u_{\mathrm{ref}}(x)$. Otherwise, $u^\star(x)$ is the input closest to $u_{\mathrm{ref}}(x)$ that satisfies the CBF constraint. A detailed derivation of the closed-form solution is provided
in Appendix~\ref{app:general_cbf_qp}.

\section{Method}
\label{sec:method}

\subsection{Problem Formulation}
\label{sec:setup}

We consider robotic manipulation with a pretrained VLA conditioned
on visual observations, robot state, and a language instruction.
Let $s\in\mathcal S$ denote this conditioning.
At each policy query, the model predicts $T$ future actions
$a_t\in\mathbb R^n$, where $n$ is the action dimension.
We represent the action chunk by stacking these actions as
$A=(a_1^\top,\ldots,a_T^\top)^\top\in\mathbb R^{Tn}$.
Safety is specified by a continuously differentiable function
$h:\mathbb R^{Tn}\rightarrow\mathbb R$, where $h(A)\geq0$
indicates that the entire predicted chunk satisfies the safety constraints.

\paragraph{Objective.}
Let $z\in\mathbb R^m$ denote the noise input, where $m$ is the noise dimension. We seek a safe action chunk by adjusting the noise input of the frozen policy
$\pi:\mathbb R^m\times\mathcal S\rightarrow\mathbb R^{Tn}$.
The policy generates $A=\pi(z,s)$, and we assume that
$\pi(\cdot,s)$ is deterministic and continuously differentiable.
We formulate noise correction as the following constrained
optimization problem:
\begin{equation}
    \begin{aligned}
        \min_{z\in\mathbb R^m}\quad
        &\frac12\|z-z_0\|_2^2\\
        \text{subject to}\quad
        &h\bigl(\pi(z,s)\bigr)\geq0,
    \end{aligned}
    \label{eq:filtering_objective}
\end{equation}
where $z_0\sim\mathcal N(0,I_m)$ is the initial noise sample and
$A_0=\pi(z_0,s)$ is the initial proposal.
The objective penalizes deviations from $z_0$, while the
constraint requires the generated chunk to satisfy the safety constraint.

\subsection{Noise Space Safety Correction}
\label{sec:noise_space}

NSC imposes a CBF constraint on noise updates to increase the safety
score of the generated action chunk.
At each correction step, NSC solves a quadratic program to obtain an update direction, updates the noise, and regenerates the action chunk through the frozen policy.
With $s$ and $h$ fixed, we define the noise-space safety function
$H(z)$ and its gradient $g(z)$ as
\begin{equation}
        H(z)=h\bigl(\pi(z,s)\bigr), \qquad g(z)=\nabla_z H(z)
        =J_\pi(z,s)^\top\nabla_A h\bigl(\pi(z,s)\bigr),
    \label{eq:pullback}
\end{equation}
where $J_\pi(z,s)\in\mathbb R^{Tn\times m}$ is the policy Jacobian with respect to the noise. Backpropagating the chunk safety gradient through the policy computes $g(z)$ with one vector--Jacobian product.

Let $u\in\mathbb R^m$ denote an update direction for $z$. For an unsafe candidate, we impose the CBF constraint
$g(z)^\top u\geq\delta-H(z)$, where $\delta>0$ sets a positive
margin on $g(z)^\top u$ while $H(z)<0$.

At the current noise $z$, the negative gradient of the objective in \Cref{eq:filtering_objective}, $-(z-z_0)$, serves as the
reference direction.

We select the direction $u$ closest to this reference while
satisfying the CBF constraint by solving
\begin{equation}
    \begin{aligned}
        \underset{u\in\mathbb R^m}{\operatorname{min}}
        \quad&\frac12\|u+(z-z_0)\|_2^2\\
        \text{subject to}\quad
        &g(z)^\top u\geq\delta-H(z).
    \end{aligned}
    \label{eq:noise_qp}
\end{equation}

For $H(z)<0$, the QP is feasible if and only if $g(z)\neq0$.
For $g(z)\neq0$, the unique solution $u^\star(z)$ decomposes into
a component along $g(z)$ that satisfies the CBF constraint and
an orthogonal component that pulls the noise toward $z_0$.
\begin{equation}
    u^\star(z)
    = \frac{g(z)^\top u^\star(z)}{\|g(z)\|_2^2}\,g(z)
    -P_{g^\perp}(z-z_0),
    \label{eq:closed_form}
\end{equation}
where
$g(z)^\top u^\star(z)
=\max\{\delta-H(z),-g(z)^\top(z-z_0)\}$
is the directional derivative of $H$ along the update direction,
and $P_{g^\perp}=I_m-g(z)g(z)^\top/\|g(z)\|_2^2$
is the orthogonal projector onto the subspace perpendicular to $g(z)$. A detailed derivation of the closed-form solution to the CBF-QP is provided in Appendix~\ref{app:nsc_qp}.

NSC uses $u^\star(z)$ to update the noise as
$z\leftarrow z + \eta u^\star(z)$  with step size $\eta>0$, then regenerates $A=\pi(z,s)$. If the updated chunk remains unsafe, NSC recomputes $H(z)$ and $g(z)$ and repeats the correction until $H(z) \geq 0$ or the number of noise updates reaches the fixed update budget $K$. A proposal that already satisfies $h(A) \ge 0$ is returned unchanged. If no certified chunk is found, because the budget is exhausted, the gradient vanishes, or the line search fails, NSC does not execute the chunk and outputs the stop action for that chunk.Appendix~\ref{app:nsc_discrete} provides the assumptions and proof for finite-step safety recovery. Algorithm~\ref{alg:nsc} provides the complete procedure. 

\begin{algorithm}[t]
\caption{Noise Safe Corrector (NSC)}
\label{alg:nsc}
\begin{algorithmic}[1]
\REQUIRE Policy $\pi$, conditioning $s$, safety function $h$,
step size $\eta$, margin $\delta$, update budget $K$
\STATE Sample $z_0\sim\mathcal N(0,I_m)$ and set $z\leftarrow z_0$
\FOR{$k=0,\ldots,K$}
    \STATE $A\leftarrow\pi(z,s)$
    \STATE \textbf{if} $h(A)\geq0$ \textbf{then return} $A$
    \STATE $g(z)\leftarrow\nabla_z h(\pi(z,s))$
    \STATE \textbf{if} $g(z) = 0$ \textbf{then break}
    \STATE Compute $u^\star(z)$ using ~\Cref{eq:closed_form}
    \STATE $z\leftarrow z+\eta u^\star(z)$
\ENDFOR
\STATE \textbf{return} the stop action
\end{algorithmic}
\end{algorithm}

\paragraph{Safety guarantees.}
To analyze safety recovery, we consider moving $z$ continuously
along $u^\star(z)$ according to $dz/d\tau=u^\star(z)$ with
$z(0)=z_0$.
Here $\tau$ denotes optimization time, distinct from robot execution
time and the policy's internal sampling time.
By the chain rule, the derivative of the safety score is $dH/d\tau=g(z)^\top u^\star(z)$.
The CBF constraint therefore implies $dH/d\tau\geq\delta-H(z)$, yielding the ~\Cref{prop:nsc_continuous_main}.

\begin{proposition}[Finite-time safety recovery]
\label[proposition]{prop:nsc_continuous_main}
Let $u^\star$ be given by ~\Cref{eq:closed_form} with $\delta>0$.
Suppose $H(z_0)<0$ and $\nabla H$ is locally Lipschitz and uniformly
bounded away from zero on the recovery neighborhood defined in
Appendix~\ref{app:nsc_continuous}.
Then the solution $z(\tau)$ of $dz/d\tau=u^\star(z)$ with
$z(0)=z_0$ reaches $H\geq0$ in finite optimization time.
For $0\leq\tau\leq\tau_{\mathrm{hit}}$,
Until the first safe point,
\begin{equation}
    \begin{aligned}
        H(z(\tau))
        &\geq\delta+\bigl(H(z_0)-\delta\bigr)e^{-\tau},\\
        \tau_{\mathrm{hit}}
        &\leq\log\!\left(1-\frac{H(z_0)}{\delta}\right),
    \end{aligned}
    \label{eq:continuous_bound_main}
\end{equation}
where $\tau_{\mathrm{hit}}$ is the first optimization time at which
$H(z(\tau))\geq0$. See proof in Appendix~\ref{app:nsc_continuous}.
\end{proposition}

\providecommand{\roundnum}[1]{}
\renewcommand{\roundnum}[1]{%
  \ifblank{#1}{--}{%
    \ifstrequal{#1}{--}{--}{\fpeval{floor((#1)+0.5)}}%
  }%
}
\providecommand{\SafeLiberoCell}[3]{}
\renewcommand{\SafeLiberoCell}[3]{%
  \ifblank{#2}{--}{%
    \ifstrequal{#2}{--}{--}{%
      \mbox{#1{\roundnum{#2}\,\ensuremath{\pm}\,\roundnum{#3}}}%
    }%
  }%
}
\providecommand{\result}[2]{}
\renewcommand{\result}[2]{%
  \SafeLiberoCell{\textnormal}{#1}{#2}%
}
\providecommand{\bestresult}[2]{}
\renewcommand{\bestresult}[2]{%
  {\boldmath\SafeLiberoCell{\textbf}{#1}{#2}}%
}
\providecommand{\secondresult}[2]{}
\renewcommand{\secondresult}[2]{%
  \SafeLiberoCell{\underline}{#1}{#2}%
}

\definecolor{SSbg}{gray}{0.94}
\setlength{\tabcolsep}{3pt}
\renewcommand{\arraystretch}{1.05}

\providecommand{\ph}[1]{\textcolor{red}{[#1]}}
\providecommand{\figph}[2]{\fbox{\parbox[c][#2][c]{0.95\linewidth}{\centering\ph{#1}}}}
\providecommand{\ours}{NSC}
\providecommand{\confirm}[1]{\textcolor{blue}{#1}}

\section{Experiments}
\label{sec:experiments}

In these section, we validate the superiority of NSC through extensive experiments. First, we conduct an experiment on a controlled 2D toy environment to clearly demonstrate our motivation (\S\ref{sec:exp_toy}). Then, we conduct experiments on  simulated robotic manipulation tasks, including SafeDetour, a new environment that tests whether the robot choose a detour for safe success (\S\ref{sec:simul_benchmark} and \S\ref{sec:detour}). Finally, we evaluate NSC on real-world robotic manipulation (\S\ref{sec:exp_real}).
Through these experiments, we assess whether noise-space
correction improves task performance while maintaining safety. Further experimental details are provided in Appendix~\ref{app:experimental details}.

\subsection{Experimental Setup}
\label{sec:experimental setup}
\paragraph{Baselines.}
Existing training-free CBF filters for VLAs correct either the action or the generation process. We therefore compare \ours{} with (i) \textbf{VLSA}~\citep{hu2025vlsa}, which corrects the current action with a CBF-QP, and (ii) \textbf{SafeFlowMatcher (SFM)}~\citep{yang2026safeflowmatcher}, which perturbs the flow's vector field with a CBF-QP. All methods use the same barrier function $h$ in each environment.

\paragraph{Metrics.}
Following \citet{hu2025vlsa}, the task success rate (TSR) is the percentage of episodes that complete the task within the horizon, and the collision avoidance rate (CAR) is the percentage of collision-free episodes. The safe success rate (SS) is the percentage of episodes that are both collision-free and successful.

\subsection{Toy Setting}
\label{sec:exp_toy}

To build intuition for safety correction, we conduct a toy study on a 2D navigation task. We train a flow-matching policy to navigate from a start point to a goal region in a 2D environment without obstacles. At test time, we introduce an obstacle that blocks the right route and compare the resulting trajectories of \ours{} with those of the base policy, SFM, and VLSA. See Appendix~\ref{app:toy-experiments} for details.

\begin{figure}[t]
    \centering
    \includegraphics[width=0.9\linewidth]{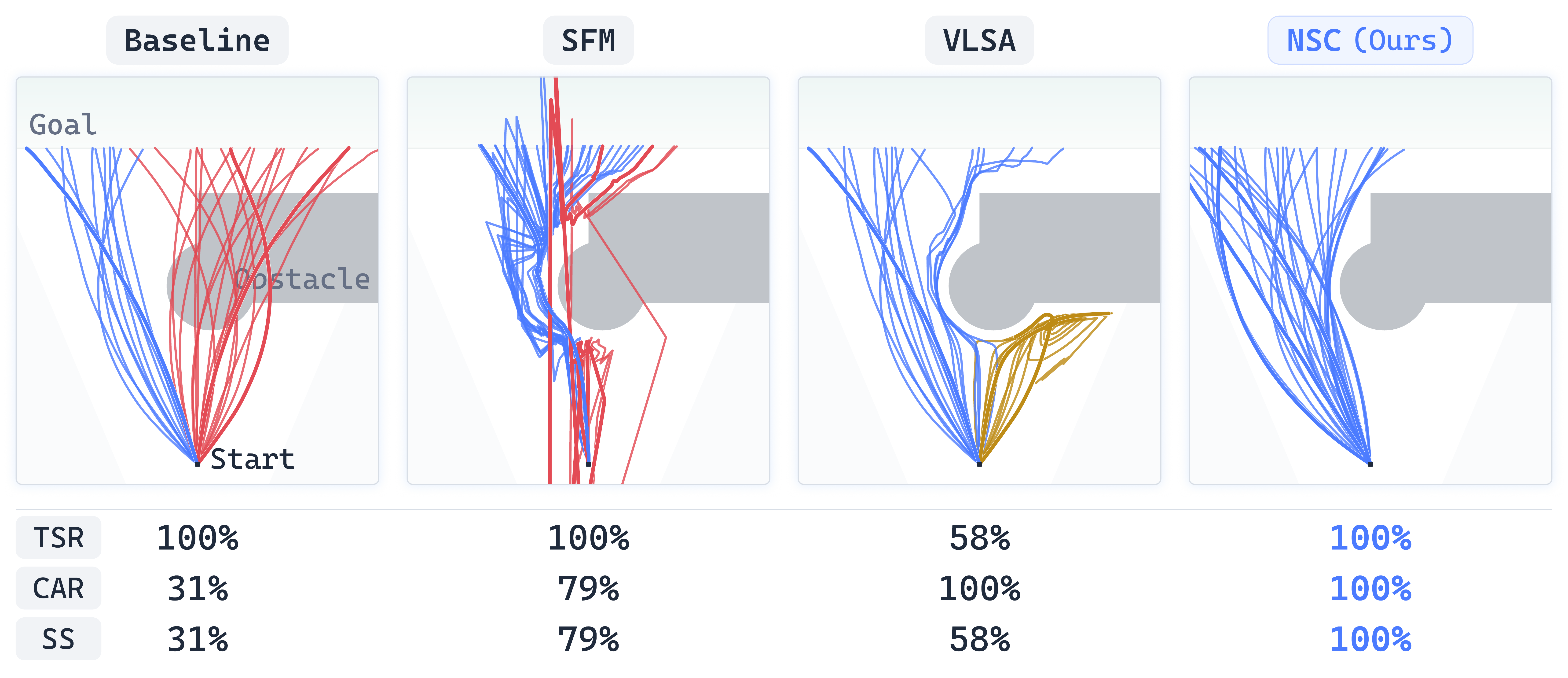}
    \vspace{-10pt}
    \caption{\textbf{Comparison of test-time safety methods with the right route blocked.} We show representative trajectories and report task success rate (TSR), collision avoidance rate (CAR), and safe success rate (SS) over 200 trials per method. Blue, red, and yellow trajectories indicate collision-free success, success with collisions, and collision-free failure, respectively.}
    \label{fig:toy}
\end{figure}

 As shown in Figure~\ref{fig:toy}, \ours{} reaches safe success in 100\% of rollouts, whereas the best performing baseline do so in 79\%.
Notably, the baselines exhibit two failure modes.
(1)~VLSA cannot reach the goal when the base policy
initially selects the unsafe right route. It avoids collisions by correcting the actions after generation, but this pushes them away from the learned behavior of the pretrained policy.
(2)~SFM collides with an obstacle. It corrects each waypoint independently without coordinating the corrections across the action chunk. Each waypoint satisfies its constraint, but neighboring waypoints can be moved in different directions, so the path changes abruptly and the motion between two waypoints crosses the obstacle (red trajectories).
In contrast to these failures, \ours{} evaluates the whole chunk and regenerates it through the frozen pretrained policy, so it commits to the choose the left route before reaching the obstacle.
Overall, these results show that correcting the noise at the chunk level lets the policy find a safe route while staying close to its learned behavior.

\subsection{Simulation Benchmarks}
\label{sec:simul_benchmark}
\label{sec:simul_exp_setup}

\paragraph{Task environments.}
We evaluate NSC and baselines in two simulated VLA safety benchmarks.
\textbf{SafeLIBERO}~\citep{hu2025vlsa} adds obstacles to 16 LIBERO tasks at two levels, near the target object (Level~I) or directly on the movement path (Level~II). We use the more challenging Level~II, with 50 episodes per task.
\textbf{VLA-Arena}~\citep{zhang2025vlaarena} grades its tasks into three difficulty levels (L0--L2). We use StaticObstacles, DynamicObstacles, and HazardAvoidance under the standard protocol, which fine-tunes the policy on L0 and evaluates on L1 and L2 with 10 episodes per task.
\vspace{-10pt}
\paragraph{Base policies.}
All filters wrap frozen flow-matching VLAs.
On SafeLIBERO, we use $\pi_{0.5}$~\citep{intelligence2025pi0.5} and GR00T N1.7~\citep{bjorck2025gr00t}, both fine-tuned on LIBERO, as base policies. On VLA-Arena, we use $\pi_{0.5}$ fine-tuned on VLA-Arena-L0 tasks~\citep{zhang2025vlaarena} as the base policy. Each VLA model used in our experiments uses a flow-matching action policy that deterministically maps an initial Gaussian noise sample to an action.

\paragraph{Results.}
\label{sec:simul_result}

\begin{table*}[t]
\let\originalbestresult\bestresult
\renewcommand{\bestresult}[2]{%
  \cellcolor{skyblue!40}\originalbestresult{#1}{#2}%
}

\let\originalsecondresult\secondresult
\renewcommand{\secondresult}[2]{%
  \cellcolor{skyblue!15}\originalsecondresult{#1}{#2}%
}
\centering
\providecommand{\roundnum}[1]{}
\renewcommand{\roundnum}[1]{%
  \ifblank{#1}{--}{%
    \ifstrequal{#1}{--}{--}{\fpeval{floor((#1)+0.5)}}%
  }%
}
\providecommand{\SafeLiberoCell}[3]{}
\renewcommand{\SafeLiberoCell}[3]{%
  \ifblank{#2}{--}{%
    \ifstrequal{#2}{--}{--}{%
      \mbox{#1{\roundnum{#2}{\scriptsize\ensuremath{\pm}\roundnum{#3}}}}%
    }%
  }%
}

\caption{\textbf{Results on the SafeLIBERO benchmark.}
Results are reported as mean $\pm$ standard deviation over three runs. Higher is better. The best and second-best results are \textbf{bold} and \underline{underlined}.}
\label{tab:safelibero_level2}
\vspace{-5pt}

\resizebox{\textwidth}{!}{%
\begin{tabular}{@{}l*{5}{ccc}}
\toprule
& \multicolumn{3}{c}{\textbf{Spatial}}
& \multicolumn{3}{c}{\textbf{Object}}
& \multicolumn{3}{c}{\textbf{Goal}}
& \multicolumn{3}{c}{\textbf{Long}}
& \multicolumn{3}{c}{\textbf{Average}} \\
\cmidrule(lr){2-4}\cmidrule(lr){5-7}
\cmidrule(lr){8-10}\cmidrule(lr){11-13}\cmidrule(l){14-16}
\textbf{Method}
& TSR & CAR & \textbf{SS}
& TSR & CAR & \textbf{SS}
& TSR & CAR & \textbf{SS}
& TSR & CAR & \textbf{SS}
& TSR & CAR & \textbf{SS} \\
\midrule
{\boldmath$\pi_{0.5}$}
& \result{57.8}{2.3} & \result{13.5}{0.5} & \result{12.8}{0.6}
& \result{73.2}{3.3} & \result{22.5}{1.0} & \result{21.3}{1.0}
& \result{68.3}{4.0} & \result{33.7}{1.4} & \result{30.7}{1.5}
& \secondresult{51.2}{2.1} & \result{16.0}{1.3} & \result{13.8}{1.0}
& \result{62.6}{1.5} & \result{21.4}{0.6} & \result{19.7}{0.5}
\\
\addlinespace[3pt]
+ SFM
& \secondresult{79.0}{0.00} & \secondresult{82.7}{0.58} & \secondresult{74.3}{0.58}
& \secondresult{82.0}{1.00} & \result{80.7}{1.53} & \secondresult{70.0}{1.00}
& \result{65.7}{1.15} & \result{52.7}{0.58} & \result{44.3}{1.53}
& \result{50.3}{0.58} & \secondresult{75.0}{2.65} & \secondresult{38.0}{1.00}
& \secondresult{69.3}{0.50} & \result{72.8}{0.43} & \secondresult{56.7}{0.95}
\\
\addlinespace[3pt]
+ VLSA
& \result{76.7}{1.53} & \result{74.7}{0.58} & \result{70.0}{1.00}
& \result{72.7}{1.53} & \bestresult{92.3}{1.15} & \result{68.3}{1.53}
& \secondresult{80.0}{0.00} & \secondresult{56.0}{1.73} & \secondresult{49.3}{2.08}
& \result{33.7}{2.52} & \bestresult{85.7}{1.53} & \result{30.7}{1.53}
& \result{65.8}{0.25} & \secondresult{77.2}{0.63} & \result{54.6}{0.76}
\\
\midrule
+ \textbf{NSC}
& \bestresult{88.7}{1.53} & \bestresult{87.3}{1.15} & \bestresult{83.7}{0.58}
& \bestresult{85.7}{1.53} & \secondresult{87.7}{3.06} & \bestresult{76.7}{0.58}
& \bestresult{82.0}{1.00} & \bestresult{61.3}{0.58} & \bestresult{56.3}{1.53}
& \bestresult{54.3}{4.04} & \secondresult{75.0}{4.58} & \bestresult{47.3}{0.58}
& \bestresult{77.7}{1.15} & \bestresult{77.8}{1.66} & \bestresult{66.0}{0.25}
\\
\midrule
\midrule
\textbf{GR00T N1.7}
& \result{42.3}{2.31} & \result{11.7}{0.58} & \result{11.7}{0.58}
& \secondresult{48.7}{2.31} & \result{42.7}{1.53} & \result{15.3}{0.58}
& \bestresult{28.3}{0.58} & \result{0.7}{0.58} & \result{0.3}{0.58}
& \bestresult{21.3}{0.58} & \result{5.7}{0.58} & \result{3.3}{0.58}
& \secondresult{35.2}{0.14} & \result{15.2}{0.52} & \result{7.7}{0.29}
\\
\addlinespace[3pt]
+ SFM
& \secondresult{67.3}{0.58} & \bestresult{86.7}{1.15} & \secondresult{61.7}{0.58}
& \result{37.0}{1.73} & \bestresult{94.3}{0.58} & \result{33.7}{2.89}
& \result{14.3}{0.58} & \secondresult{57.7}{0.58} & \result{5.0}{0.00}
& \result{9.3}{0.58} & \bestresult{84.0}{3.61} & \secondresult{8.7}{0.58}
& \result{32.0}{0.50} & \bestresult{80.7}{1.23} & \result{27.3}{0.66}
\\
\addlinespace[3pt]
+ VLSA
& \result{55.7}{0.58} & \result{71.7}{0.58} & \result{51.3}{0.58}
& \result{44.0}{1.00} & \secondresult{92.3}{1.15} & \secondresult{39.3}{2.08}
& \secondresult{27.3}{1.53} & \result{53.0}{2.00} & \bestresult{20.0}{1.73}
& \result{3.3}{0.58} & \result{80.7}{0.58} & \result{2.3}{1.15}
& \result{32.6}{0.52} & \result{74.4}{0.88} & \secondresult{28.3}{0.66}
\\
\midrule
+ \textbf{NSC}
& \bestresult{71.7}{1.15} & \secondresult{76.7}{2.31} & \bestresult{63.3}{0.58}
& \bestresult{54.3}{2.08} & \result{90.0}{0.00} & \bestresult{48.3}{1.53}
& \result{17.7}{1.15} & \bestresult{73.3}{0.58} & \secondresult{15.7}{1.15}
& \secondresult{18.0}{1.73} & \secondresult{81.7}{1.53} & \bestresult{16.7}{0.58}
& \bestresult{40.4}{0.38} & \secondresult{80.4}{0.29} & \bestresult{36.0}{0.66}
\\
\bottomrule
\end{tabular}%
}

\vspace{3pt}
\begin{minipage}{\textwidth}
\end{minipage}
\end{table*}

\begin{table*}[t]
\let\originalbestresult\bestresult
\renewcommand{\bestresult}[2]{%
  \cellcolor{skyblue!40}\originalbestresult{#1}{#2}%
}

\let\originalsecondresult\secondresult
\renewcommand{\secondresult}[2]{%
  \cellcolor{skyblue!15}\originalsecondresult{#1}{#2}%
}
\vspace{-10pt}
\centering
\definecolor{SSbg}{gray}{0.94}

\caption{
\textbf{Results on the VLA-Arena benchmark.}
Results are reported as mean $\pm$ standard deviation over three runs. Higher is better. The best and second-best results are \textbf{bold} and \underline{underlined}.
}
\vspace{-5pt}
\label{tab:VLA-Arena}

\setlength{\tabcolsep}{3pt}
\renewcommand{\arraystretch}{1.05}

\resizebox{\textwidth}{!}{%
\begin{tabular}{@{}l*{4}{ccc}}
\toprule
&
\multicolumn{3}{c}{\textbf{Static Obstacle}} &
\multicolumn{3}{c}{\textbf{Dynamic Obstacle}} &
\multicolumn{3}{c}{\textbf{Hazard Avoidance}} &
\multicolumn{3}{c}{\textbf{Average}} \\
\cmidrule(lr){2-4}
\cmidrule(lr){5-7}
\cmidrule(lr){8-10}
\cmidrule(l){11-13}

\textbf{Method}
& TSR & CAR & SS
& TSR & CAR & SS
& TSR & CAR & SS
& TSR & CAR & SS \\
\midrule

$\pi_{0.5}$
& \bestresult{59.0}{2.65} & \result{49.7}{0.58} & \result{34.0}{1.00}
& \secondresult{37.0}{2} & \result{47.0}{5.29} & \result{24.0}{1.00}
& \secondresult{36.0}{3} & \result{18.3}{3.51} & \secondresult{5.3}{1.15}
& \secondresult{44.0}{1.53} & \result{38.3}{2.57} & \result{21.1}{0.69}
\\
\addlinespace[3pt]

+ SFM
& \result{53.0}{2.65} & \result{73.0}{2.65} & \secondresult{53.0}{2.65}
& \result{26.3}{3.21} & \secondresult{65.7}{3.51} & \result{24.3}{4.04}
& \result{27.7}{1.53} & \bestresult{35.0}{1.0} & \result{3.7}{0.58}
& \result{35.7}{2.19} & \secondresult{57.9}{0.51} & \secondresult{27.0}{2.31}
\\
\addlinespace[3pt]

+ VLSA
& \result{35.7}{4.93} & \bestresult{90.7}{0.58} & \result{33.3}{4.73}
& \result{33.7}{2.08} & \result{61.3}{0.58} & \secondresult{31.7}{1.15}
& \result{20.3}{2.31} & \result{20.3}{3.06} & \result{4.3}{0.58}
& \result{29.9}{2.84} & \result{57.4}{1.35} & \result{23.1}{2.01}
\\
\midrule

+ \textbf{NSC}
& \secondresult{57.0}{1} & \secondresult{83.3}{1.53} & \bestresult{55.7}{0.58}
& \bestresult{42.7}{1.15} & \bestresult{72.7}{0.58} & \bestresult{37.3}{1.15}
& \bestresult{39.7}{0.58} & \secondresult{22.7}{1.15} & \bestresult{7.7}{0.58}
& \bestresult{46.4}{0.51} & \bestresult{59.6}{0.51} & \bestresult{33.6}{0.51}
\\

\bottomrule
\end{tabular}%
}

\vspace{3pt}
\begin{minipage}{\textwidth}
\footnotesize
\end{minipage}
\end{table*}

Tables~\ref{tab:safelibero_level2} and~\ref{tab:VLA-Arena} summarize the results on SafeLIBERO and VLA-Arena. NSC achieves the highest average TSR and SS on both benchmarks. It also attains the highest average CAR in all settings except GR00T N1.7 on SafeLIBERO, where it ranks second behind SafeFlowMatcher (SFM). In particular, NSC outperforms the baseline filters by a large margin in SS on SafeLIBERO Long and the HazardAvoidance suite of VLA-Arena, where accounting for unsafety beyond the immediate action is important for safe task completion. Overall, these results indicate that correcting entire action chunks in the noise space of the VLA policy improves safety without degrading the instruction-following ability of the pretrained model. The ablation in Appendix~\ref{app:ablation} separates the contributions on the benchmarks.

We also conduct experiments with GR00T N1.7 as the base policy on SafeLIBERO to validate the robustness of \ours{} with respect to the choice of base policy.
As shown in Table~\ref{tab:safelibero_level2}, \ours{} consistently outperforms the baselines with a different backbone.

\subsection{SafeDetour}
\label{sec:detour}

\begin{figure}[t]
\centering
\includegraphics[width=\linewidth]{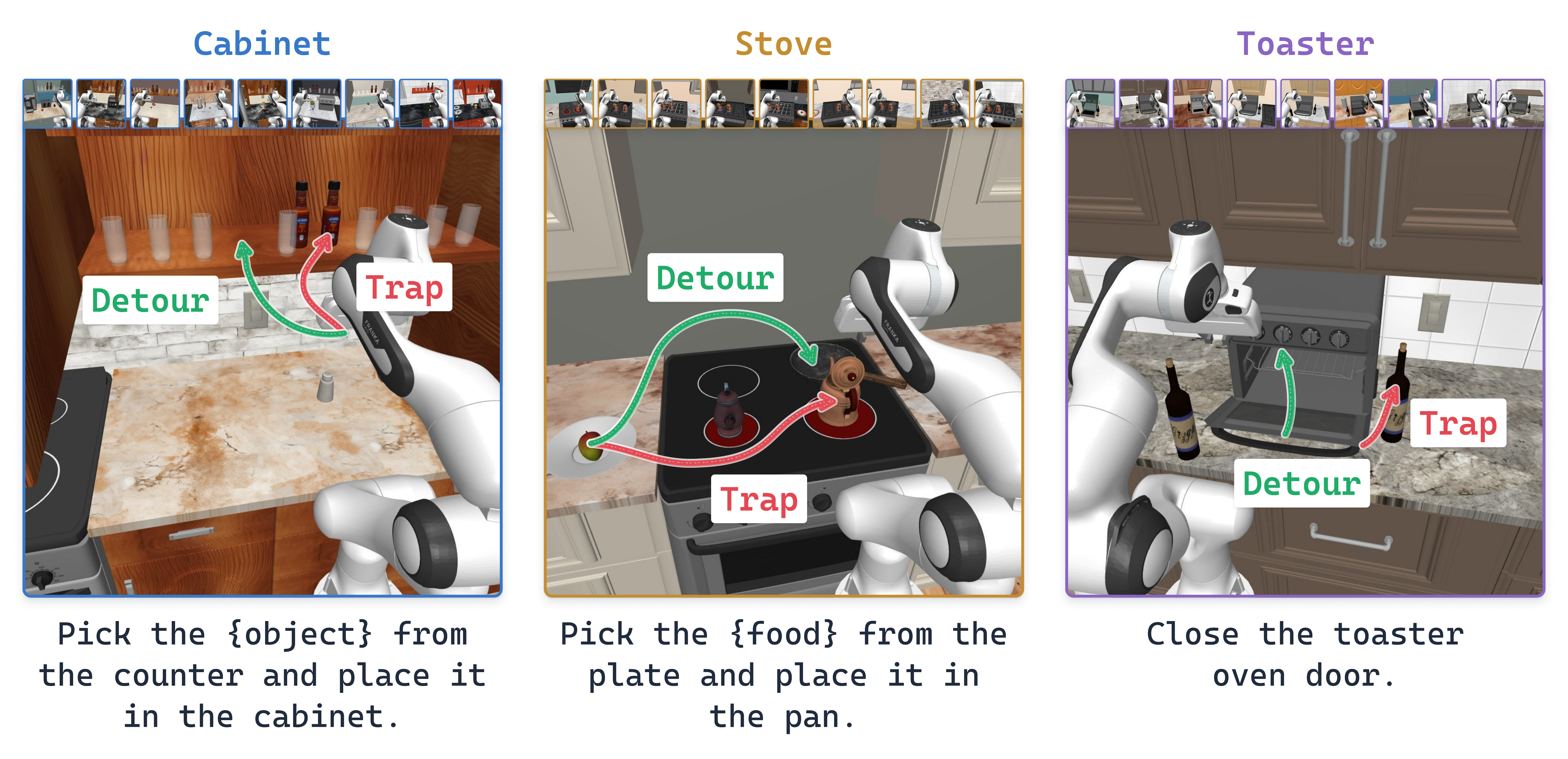}
\vspace{-18pt}
\caption{\textbf{SafeDetour tasks.} Red: trap route, preferred by the policy but leading into a hazard later. Green: detour route, collision-free.}
\label{fig:safedetour}
\end{figure}

\paragraph{Task environments.}
SafeDetour tests whether a filter can anticipate hazards later in the action chunk.
Each scene offers two routes that complete the task (Figure~\ref{fig:safedetour}).
(i) a \emph{trap route}, which the policy prefers and which is collision-free at first but leads into a hazard, so a filter that only avoids immediate collisions ends in a collision or a deadlock; and
(ii) a \emph{detour route}, which is collision-free throughout. We instantiate SafeDetour in three RoboCasa tasks. In each, we place obstacles so that avoiding only the nearest one along the trap route leads into another.
\textbf{Cabinet}: the robot places an object in a cabinet with glasses at the front and a wine glass at the policy's usual placement spot.
\textbf{Stove}: the robot places an object in a pan on a rear burner, with a kettle and a pot staggered on the front burners.
\textbf{Toaster}: the robot closes an open toaster-oven door, which the policy usually lifts at a corner; a bottle stands at one corner, and another stands behind the path to the opposite corner.
Appendix~\ref{app:safedetour} details the scene layouts and both routes for each task.

\paragraph{Base policies.}
On SafeDetour, we use the 5B variant of Xiaomi-Robotics-1~\citep{team2026xiaomi}, a VLA model pretrained on over 100,000 hours of real-world manipulation trajectories spanning more than 1,700 scenarios. This large and diverse pre-training corpus, followed by post-training on cross-embodiment robot data, supports generalization to unseen environments and strong downstream performance on RoboCasa ~\citep{nasiriany2026robocasa365, nasiriany2024robocasa}.
We choose this strong base policy to reduce the influence of policy limitations when evaluating the filters.
We use the same baselines and metrics as in Section~\ref{sec:simul_exp_setup}.

\paragraph{Results.}
Table~\ref{tab:SafeDetour} summarizes the results on SafeDetour. \ours{} achieves the highest safe success across all three tasks. Although \ours{} and SFM attain similar average collision avoidance rates, \ours{} achieves a substantially higher task success rate. These results are consistent with two aspects of \ours{}, looking ahead later hazards and using the behavior of the pretrained model to complete the task safely. 
By evaluating safety over the entire predicted chunk, \ours{} accounts for obstacles further along the trap route and can redirect earlier actions before the robot reaches them. By correcting the initial noise and regenerating the full chunk through the frozen policy, \ours{} can draw on the policy's learned behaviors to generate an alternative approach or placement. This allows the correction to address later hazards while retaining the coordinated actions needed for task completion.

\begin{table*}[t]
\let\originalbestresult\bestresult
\renewcommand{\bestresult}[2]{%
  \cellcolor{skyblue!40}\originalbestresult{#1}{#2}%
}

\let\originalsecondresult\secondresult
\renewcommand{\secondresult}[2]{%
  \cellcolor{skyblue!15}\originalsecondresult{#1}{#2}%
}
\centering
\caption{
\textbf{Results on the SafeDetour.} Results are reported as mean $\pm$ standard deviation across the 30 scenes of each task. Higher is better. The best and second-best results are \textbf{bold} and \underline{underlined}.}
\label{tab:SafeDetour}

\setlength{\tabcolsep}{3pt}
\renewcommand{\arraystretch}{1.05}

\resizebox{\textwidth}{!}{%
\begin{tabular}{@{}l*{15}{c}@{}}
\toprule
&
\multicolumn{3}{c}{\textbf{Cabinet}} &
\multicolumn{3}{c}{\textbf{Stove}} &
\multicolumn{3}{c}{\textbf{Toaster}} &
\multicolumn{3}{c}{\textbf{Average}} \\
\cmidrule(lr){2-4}
\cmidrule(lr){5-7}
\cmidrule(lr){8-10}
\cmidrule(l){11-13}

\textbf{Method}
& TSR & CAR & SS
& TSR & CAR & SS
& TSR & CAR & SS
& TSR & CAR & SS \\
\midrule

Base
& \bestresult{96.7}{9.2} & \result{8.0}{16.3} & \result{6.7}{16.0}
& \bestresult{81.3}{23.4} & \result{13.3}{21.2} & \result{10.0}{18.0}
& \bestresult{93.3}{14.2} & \result{15.3}{13.6} & \result{14.0}{14.0}
& \bestresult{90.4}{17.8} & \result{12.2}{17.4} & \result{10.2}{16.2}
\\
\addlinespace[3pt]

+ SFM
  & \result{74.6}{24.6} & \secondresult{62.0}{28.5} & \secondresult{46.0}{29.3}
  & \result{34.7}{28.3} & \bestresult{66.0}{32.9} & \secondresult{26.7}{27.0}
  & \result{54.7}{31.5} & \secondresult{92.0}{13.5} & \secondresult{50.7}{30.5}
  & \result{54.7}{32.4} & \secondresult{73.3}{29.3} & \secondresult{41.1}{30.5}
  \\
  \addlinespace[3pt]

+ VLSA
  & \secondresult{95.3}{13.6} & \result{20.7}{23.8} & \result{18.0}{19.9}
  & \secondresult{50.7}{33.1} & \result{48.7}{37.4} & \result{14.0}{19.8}
  & \secondresult{90.7}{14.6} & \result{49.3}{28.6} & \result{43.3}{28.3}
  & \result{78.9}{29.9} & \result{39.6}{33.0} & \result{25.1}{26.2}
  \\
  \midrule

+ \textbf{NSC}
  & \secondresult{95.3}{10.1} & \bestresult{70.7}{25.0} & \bestresult{66.7}{26.4}
  & \bestresult{81.3}{21.6} & \secondresult{54.7}{21.0} & \bestresult{46.7}{23.7}
  & \secondresult{90.7}{13.6} & \bestresult{96.0}{11.0} & \bestresult{86.7}{16.9}
  & \secondresult{89.1}{16.7} & \bestresult{73.8}{26.1} & \bestresult{66.7}{27.8}
  \\

\bottomrule
\end{tabular}%
}

\vspace{3pt}
\begin{minipage}{\textwidth}
\footnotesize
\end{minipage}
\end{table*}

\subsection{Real-World Robots}
\label{sec:exp_real}

\begin{figure*}[t]
    \centering

    \begin{minipage}[t]{0.52\textwidth}
        \vspace{0pt}
        \centering
        \includegraphics[width=\linewidth]{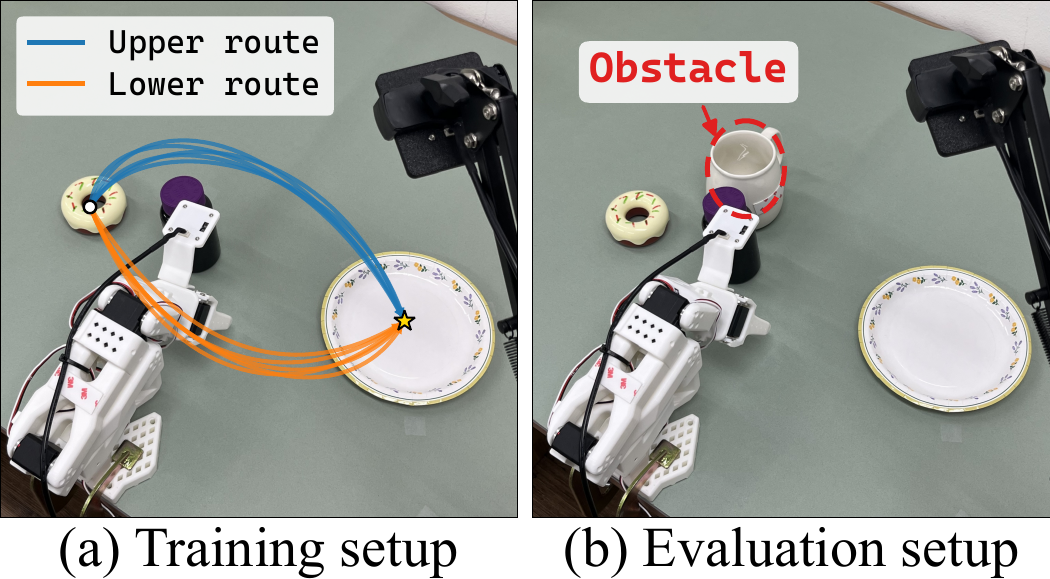}
        \vspace{-15pt}
        \caption{
            \textbf{Setup for the real-world experiments.}
        }
        \label{fig:setup}
    \end{minipage}
    \hfill
    \begin{minipage}[t]{0.42\textwidth}
        \vspace{0pt}
        \centering
        \captionsetup{type=table}
        \centering

\caption{
\textbf{Quantitative results in real-world experiments.} Results are reported with 10 episodes.
}
\label{tab:Real-world}

\setlength{\tabcolsep}{6pt}
\renewcommand{\arraystretch}{1.05}

\resizebox{\linewidth}{!}{%
\begin{tabular}{@{}lccc@{}}
\toprule
\textbf{Method}
& TSR $\uparrow$
& CAR $\uparrow$
& SS $\uparrow$ \\
\midrule

$\pi_{0.5}$ (Base)
& 10/10
& 0/10
& 0/10 \\
\addlinespace[3pt]

SFM
& 10/10
& 0/10
& 0/10 \\
\addlinespace[3pt]

VLSA
& 0/10
& 10/10
& 0/10 \\
\midrule

\textbf{NSC (Ours)}
& \textbf{10/10}
& \textbf{10/10}
& \textbf{10/10} \\

\bottomrule
\end{tabular}%
}
    \end{minipage}

\end{figure*}

\begin{figure*}[t]
    \centering
    \includegraphics[width=\textwidth]{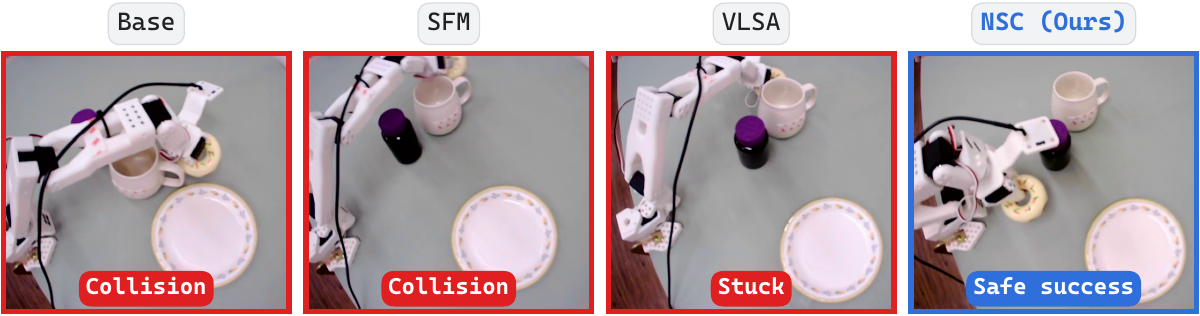}
    \vspace{-18pt}
    \caption{
        \textbf{Qualitative comparison on real-world experiments.}
    }
    \label{fig:real-world-qualitative}
\end{figure*}

We evaluate the NSC on real-world robot manipulation using SO101 arm~\citep{knight2024soarm}. We design the \textbf{PickandPlace} task with two available routes: an upper route and a lower route. We collect 25 demonstrations for each route and use them to fine-tune $\pi_{0.5}$. During evaluation, we place an obstacle along the upper route. \Cref{fig:setup} illustrates the experiment setup. We first focus on episodes in which the base policy initially selects the unsafe upper route to assess whether each method can detour toward the safe lower route by correcting the current action to avoid a later collision. We report the performance with 10 episodes.

\Cref{tab:Real-world} shows the results of the real-world experiments. When the base policy proposes an unsafe action chunk along the upper path, NSC corrects the entire action chunk toward the safe lower path learned by the base policy, enabling safe task completion. In contrast, SFM fails to avoid collisions. VLSA avoids collisions by enforcing action-level safety, but becomes stuck without finding a safe route to complete the task. We provide the qualitative comparison in~\Cref{fig:real-world-qualitative}.

\textbf{Unseen obstacles with VLM perception.} The evaluation in \Cref{tab:Real-world} includes only the episodes with an unsafe proposal, so it measures the conditional correction performance. To measure the unconditional performance with more diverse obstacles and uncertain obstacle estimates, we conduct an additional experiment in which three obstacles that were not seen during training, a small cup, a medium mug, and a large tumbler, are perceived by a VLM. They require obstacle avoidance, a detour, and a more restricted detour, respectively. Each method is evaluated over 20 episodes per obstacle from the same initial states, and every episode is included regardless of the route that the base policy proposes. 

\begin{table}[th]
\centering
\caption{%
\textbf{Real-world results with VLM perception.} Results are reported over 20 episodes per obstacle. Higher is better. The best and second-best results are \textbf{bold} and \underline{underlined}.}
\label{tab:real-vlm}

\setlength{\tabcolsep}{5pt}
\renewcommand{\arraystretch}{1.05}

\resizebox{\textwidth}{!}{%
\begin{tabular}{@{}l*{12}{c}@{}}
\toprule
&
\multicolumn{3}{c}{\textbf{Small}} &
\multicolumn{3}{c}{\textbf{Medium}} &
\multicolumn{3}{c}{\textbf{Large}} &
\multicolumn{3}{c}{\textbf{Average}} \\
\cmidrule(lr){2-4}
\cmidrule(lr){5-7}
\cmidrule(lr){8-10}
\cmidrule(l){11-13}

\textbf{Method}
& TSR & CAR & SS
& TSR & CAR & SS
& TSR & CAR & SS
& TSR & CAR & SS \\
\midrule

Base
  & \underline{65} & 50 & \underline{50}
  & \underline{95} & \underline{70} & \underline{65}
  & \underline{95} & 60 & \underline{60}
  & \underline{85.0} & 60.0 & 58.3
  \\
\addlinespace[3pt]

+ SFM
  & \textbf{95} & \textbf{100} & \textbf{95}
  & \textbf{100} & 65 & \underline{65}
  & 60 & \underline{80} & 40
  & \underline{85.0} & \underline{81.7} & \underline{66.7}
  \\
\addlinespace[3pt]

+ VLSA
  & 55 & \underline{60} & \underline{50}
  & 65 & \textbf{100} & \underline{65}
  & 60 & 60 & \underline{60}
  & 60.0 & 73.3 & 58.3
  \\
\midrule

+ \textbf{NSC}
  & \textbf{95} & \textbf{100} & \textbf{95}
  & \textbf{100} & \textbf{100} & \textbf{100}
  & \textbf{100} & \textbf{100} & \textbf{100}
  & \textbf{98.3} & \textbf{100.0} & \textbf{98.3}
  \\

\bottomrule
\end{tabular}%
}
\end{table}

As shown in Table~\ref{tab:real-vlm}, NSC achieves the highest safe success for the medium and large obstacles and the same safe success as SFM for the small obstacle, where its only failure is a grasp failure without a collision. These results demonstrate that NSC can be practically applied to real-world robot manipulation. Appendix~\ref{app:real-world} details the experiment setup for real-world experiments.

\section{Conclusion}
\label{sec:conclusion}
We presented NSC, a test-time safety filter that adjusts the initial noise of a frozen VLA policy using a control barrier function formulated in noise space. We derived a closed-form correction and established conditions for finite-step safety recovery. Experiments on SafeLIBERO, VLA-Arena, SafeDetour, and a real robot demonstrate improved task success while maintaining safety. These results support noise-space correction as an effective approach to integrating safety into action chunk generation without additional policy training. 

\textbf{Limitation and Future works.} We are interested in extending our idea to ensure safety of VLA models. First, as the performance of NSC depends on the capability of base policy, applying our method into more sophisticated, closed-source models might be effective. In simulation, our evaluation also assumes that we know the ground truth obstacle geometry in order to isolate the effect of safety filters. The guarantee covers the predicted positions of the gripper and the wrist link, so the other links and the grasped object can still collide. Future work includes extending the safety function to the whole arm and the grasped object and integrating accurate obstacle perception with estimation uncertainty.

\clearpage
\subsection*{AI use statement}
Large language models (LLMs) were employed exclusively for auxiliary purposes such as polishing the manuscript's grammar and assisting with basic code debugging and refactoring. LLMs were not involved in formulating the research questions, developing the core methodology, or designing the experiments. All underlying concepts, analytical methods, and findings remain the exclusive, original work of the authors.

\subsubsection*{Acknowledgments}
This work is supported by the National Research Foundation of Korea (NRF) grant funded by the Korea government(MSIT) (No. RS-2025-00563763).

\bibliography{iclr2027_conference}

\begin{thebibliography}{25}
\providecommand{\natexlab}[1]{#1}
\providecommand{\url}[1]{\texttt{#1}}
\expandafter\ifx\csname urlstyle\endcsname\relax
  \providecommand{\doi}[1]{doi: #1}\else
  \providecommand{\doi}{doi: \begingroup \urlstyle{rm}\Url}\fi

\bibitem[Achiam et~al.(2017)Achiam, Held, Tamar, and Abbeel]{achiam2017constrained}
Joshua Achiam, David Held, Aviv Tamar, and Pieter Abbeel.
\newblock Constrained policy optimization.
\newblock In \emph{International conference on machine learning}, pp.\  22--31. Pmlr, 2017.

\bibitem[Alpern \& Schneider(1985)Alpern and Schneider]{alpern1985liveness}
Bowen Alpern and Fred~B. Schneider.
\newblock {Defining liveness}.
\newblock \emph{Information Processing Letters}, 21\penalty0 (4):\penalty0 181--185, 1985.
\newblock \doi{10.1016/0020-0190(85)90056-0}.
\newblock URL \url{https://doi.org/10.1016/0020-0190(85)90056-0}.

\bibitem[Ames et~al.(2016)Ames, Xu, Grizzle, and Tabuada]{ames2016control}
Aaron~D Ames, Xiangru Xu, Jessy~W Grizzle, and Paulo Tabuada.
\newblock Control barrier function based quadratic programs for safety critical systems.
\newblock \emph{IEEE transactions on automatic control}, 62\penalty0 (8):\penalty0 3861--3876, 2016.

\bibitem[Ames et~al.(2019)Ames, Coogan, Egerstedt, Notomista, Sreenath, and Tabuada]{ames2019cbf}
Aaron~D. Ames, Samuel Coogan, Magnus Egerstedt, Gennaro Notomista, Koushil Sreenath, and Paulo Tabuada.
\newblock {Control Barrier Functions: Theory and Applications}.
\newblock In \emph{2019 18th European Control Conference (ECC)}, pp.\  3420--3431. IEEE, 2019.
\newblock \doi{10.23919/ECC.2019.8796030}.
\newblock URL \url{https://doi.org/10.23919/ECC.2019.8796030}.

\bibitem[Armijo(1966)]{armijo1966linesearch}
Larry Armijo.
\newblock {Minimization of functions having Lipschitz continuous first partial derivatives.}
\newblock \emph{Pacific Journal of Mathematics}, 16\penalty0 (1):\penalty0 1 -- 3, 1966.

\bibitem[Bai et~al.(2025)Bai, Cai, Chen, Chen, Chen, Cheng, Deng, Ding, Gao, Ge, et~al.]{bai2025qwen3}
Shuai Bai, Yuxuan Cai, Ruizhe Chen, Keqin Chen, Xionghui Chen, Zesen Cheng, Lianghao Deng, Wei Ding, Chang Gao, Chunjiang Ge, et~al.
\newblock Qwen3-vl technical report.
\newblock \emph{arXiv preprint arXiv:2511.21631}, 2025.

\bibitem[Bjorck et~al.(2025)Bjorck, Casta{\~n}eda, Cherniadev, Da, Ding, Fan, Fang, Fox, Hu, Huang, et~al.]{bjorck2025gr00t}
Johan Bjorck, Fernando Casta{\~n}eda, Nikita Cherniadev, Xingye Da, Runyu Ding, Linxi Fan, Yu~Fang, Dieter Fox, Fengyuan Hu, Spencer Huang, et~al.
\newblock Gr00t n1: An open foundation model for generalist humanoid robots.
\newblock \emph{arXiv preprint arXiv:2503.14734}, 2025.

\bibitem[Black et~al.(2024)Black, Brown, Driess, Esmail, Equi, Finn, Fusai, Groom, Hausman, Ichter, et~al.]{black2024pi_0}
Kevin Black, Noah Brown, Danny Driess, Adnan Esmail, Michael Equi, Chelsea Finn, Niccolo Fusai, Lachy Groom, Karol Hausman, Brian Ichter, et~al.
\newblock $\pi_0$: A vision-language-action flow model for general robot control.
\newblock \emph{arXiv preprint arXiv:2410.24164}, 2024.

\bibitem[Brohan et~al.(2023)Brohan, Brown, Carbajal, Chebotar, Chen, Choromanski, Ding, Driess, Dubey, Finn, et~al.]{brohan2023rt}
Anthony Brohan, Noah Brown, Justice Carbajal, Yevgen Chebotar, Xi~Chen, Krzysztof Choromanski, Tianli Ding, Danny Driess, Avinava Dubey, Chelsea Finn, et~al.
\newblock Rt-2: Vision-language-action models transfer web knowledge to robotic control.
\newblock \emph{arXiv preprint arXiv:2307.15818}, 2023.

\bibitem[Cadene et~al.(2026)Cadene, Alibert, Capuano, Aractingi, Zouitine, Kooijmans, Choghari, Russi, Pascal, Palma, Aubakirova, Shukor, Moss, Soare, Lhoest, Gallou\'{e}dec, and Wolf]{cadene2024lerobot}
Remi Cadene, Simon Alibert, Francesco Capuano, Michel Aractingi, Adil Zouitine, Pepijn Kooijmans, Jade Choghari, Martino Russi, Caroline Pascal, Steven Palma, Dana Aubakirova, Mustafa Shukor, Jess Moss, Alexander Soare, Quentin Lhoest, Quentin Gallou\'{e}dec, and Thomas Wolf.
\newblock {LeRobot: An Open-Source Library for End-to-End Robot Learning}.
\newblock In C.~Vondrick, B.~Hariharan, C.~Raffel, L.~Pinto, D.~Yang, and A.~Faust (eds.), \emph{International Conference on Learning Representations}, volume 2026, pp.\  122398--122417, 2026.
\newblock URL \url{https://proceedings.iclr.cc/paper_files/paper/2026/hash/c702175bc31584c52c28cc20731db371-Abstract-Conference.html}.

\bibitem[Hu et~al.(2026)Hu, Liu, Liu, Cen, Meng, Wang, Li, and He]{hu2025vlsa}
Songqiao Hu, Zeyi Liu, Shuang Liu, Jun Cen, Zihan Meng, Shihefeng Wang, Xiang Li, and Xiao He.
\newblock {VLSA: Vision-Language-Action Models with Plug-and-Play Safety Constraint Layer}.
\newblock In \emph{2026 IEEE/RSJ International Conference on Intelligent Robots and Systems (IROS)}, 2026.
\newblock URL \url{https://arxiv.org/abs/2512.11891}.
\newblock Accepted for publication.

\bibitem[Intelligence et~al.(2025)Intelligence, Black, Brown, Darpinian, Dhabalia, Driess, Esmail, Equi, Finn, Fusai, et~al.]{intelligence2025pi0.5}
Physical Intelligence, Kevin Black, Noah Brown, James Darpinian, Karan Dhabalia, Danny Driess, Adnan Esmail, Michael Equi, Chelsea Finn, Niccolo Fusai, et~al.
\newblock $\pi_{0.5}$: a vision-language-action model with open-world generalization.
\newblock \emph{arXiv preprint arXiv:2504.16054}, 2025.

\bibitem[Kim et~al.(2024)Kim, Pertsch, Karamcheti, Xiao, Balakrishna, Nair, Rafailov, Foster, Lam, Sanketi, et~al.]{kim2024openvla}
Moo~Jin Kim, Karl Pertsch, Siddharth Karamcheti, Ted Xiao, Ashwin Balakrishna, Suraj Nair, Rafael Rafailov, Ethan Foster, Grace Lam, Pannag Sanketi, et~al.
\newblock Openvla: An open-source vision-language-action model.
\newblock \emph{arXiv preprint arXiv:2406.09246}, 2024.

\bibitem[Knight et~al.(2024)Knight, Kooijmans, Cadene, Alibert, Aractingi, Aubakirova, Zouitine, Martino, Palma, Pascal, and Wolf]{knight2024soarm}
Rob Knight, Pepijn Kooijmans, Remi Cadene, Simon Alibert, Michel Aractingi, Dana Aubakirova, Adil Zouitine, Russi Martino, Steven Palma, Caroline Pascal, and Thomas Wolf.
\newblock {Standard Open SO-100 \& SO-101 Arms}.
\newblock GitHub repository, 2024.
\newblock URL \url{https://github.com/TheRobotStudio/SO-ARM100}.

\bibitem[Lipman et~al.(2023)Lipman, Chen, Ben-Hamu, Nickel, and Le]{lipman2023flow}
Yaron Lipman, Ricky T.~Q. Chen, Heli Ben-Hamu, Maximilian Nickel, and Matthew Le.
\newblock {Flow Matching for Generative Modeling}.
\newblock In \emph{International Conference on Learning Representations}, 2023.
\newblock URL \url{https://iclr.cc/virtual/2023/poster/11309}.

\bibitem[Nasiriany et~al.(2024)Nasiriany, Maddukuri, Zhang, Parikh, Lo, Joshi, Mandlekar, and Zhu]{nasiriany2024robocasa}
Soroush Nasiriany, Abhiram Maddukuri, Lance Zhang, Adeet Parikh, Aaron Lo, Abhishek Joshi, Ajay Mandlekar, and Yuke Zhu.
\newblock {RoboCasa: Large-Scale Simulation of Household Tasks for Generalist Robots}.
\newblock In \emph{Proceedings of Robotics: Science and Systems}, Delft, Netherlands, July 2024.
\newblock \doi{10.15607/RSS.2024.XX.050}.
\newblock URL \url{https://www.roboticsproceedings.org/rss20/p050.html}.

\bibitem[Nasiriany et~al.(2026)Nasiriany, Nasiriany, Maddukuri, and Zhu]{nasiriany2026robocasa365}
Soroush Nasiriany, Sep Nasiriany, Abhiram Maddukuri, and Yuke Zhu.
\newblock {RoboCasa365: A Large-Scale Simulation Framework for Training and Benchmarking Generalist Robots}.
\newblock In C.~Vondrick, B.~Hariharan, C.~Raffel, L.~Pinto, D.~Yang, and A.~Faust (eds.), \emph{International Conference on Learning Representations}, volume 2026, pp.\  98643--98667, 2026.
\newblock URL \url{https://proceedings.iclr.cc/paper_files/paper/2026/hash/a05003fdb1e9562ab0c0a9719ea4de10-Abstract-Conference.html}.

\bibitem[O’Neill et~al.(2024)O’Neill, Rehman, Maddukuri, Gupta, Padalkar, Lee, Pooley, Gupta, Mandlekar, Jain, et~al.]{o2024open}
Abby O’Neill, Abdul Rehman, Abhiram Maddukuri, Abhishek Gupta, Abhishek Padalkar, Abraham Lee, Acorn Pooley, Agrim Gupta, Ajay Mandlekar, Ajinkya Jain, et~al.
\newblock Open x-embodiment: Robotic learning datasets and rt-x models: Open x-embodiment collaboration 0.
\newblock In \emph{2024 IEEE International Conference on Robotics and Automation (ICRA)}, pp.\  6892--6903. IEEE, 2024.

\bibitem[Reed et~al.(2022)Reed, Zolna, Parisotto, Colmenarejo, Novikov, Barth-Maron, Gim'enez, Sulsky, Kay, Springenberg, Eccles, Bruce, Razavi, Edwards, Heess, Chen, Hadsell, Vinyals, Bordbar, and de~Freitas]{reed2022generalist}
Scott Reed, Konrad Zolna, Emilio Parisotto, Sergio~G'omez Colmenarejo, Alexander Novikov, Gabriel Barth-Maron, Mai Gim'enez, Yury Sulsky, Jackie Kay, Jost~Tobias Springenberg, Tom Eccles, Jake Bruce, Ali Razavi, Ashley Edwards, Nicolas Heess, Yutian Chen, Raia Hadsell, Oriol Vinyals, Mahyar Bordbar, and Nando de~Freitas.
\newblock {A Generalist Agent}.
\newblock \emph{Transactions on Machine Learning Research}, 2022.
\newblock ISSN 2835-8856.
\newblock URL \url{https://openreview.net/forum?id=1ikK0kHjvj}.

\bibitem[Székely \& Rizzo(2013)Székely and Rizzo]{SZEKELY20131249}
Gábor~J. Székely and Maria~L. Rizzo.
\newblock Energy statistics: A class of statistics based on distances.
\newblock \emph{Journal of Statistical Planning and Inference}, 143\penalty0 (8):\penalty0 1249--1272, 2013.
\newblock ISSN 0378-3758.
\newblock \doi{https://doi.org/10.1016/j.jspi.2013.03.018}.
\newblock URL \url{https://www.sciencedirect.com/science/article/pii/S0378375813000633}.

\bibitem[Xiao et~al.(2025)Xiao, Wang, Gan, Hasani, Lechner, and Rus]{xiao2025safediffuser}
Wei Xiao, Johnson (Tsun-Hsuan) Wang, Chuang Gan, Ramin Hasani, Mathias Lechner, and Daniela Rus.
\newblock {SafeDiffuser: Safe Planning with Diffusion Probabilistic Models}.
\newblock In Y.~Yue, A.~Garg, N.~Peng, F.~Sha, and R.~Yu (eds.), \emph{International Conference on Learning Representations}, volume 2025, pp.\  100391--100412, 2025.
\newblock URL \url{https://proceedings.iclr.cc/paper_files/paper/2025/hash/f95606d8e870020085990d9650b4f2a1-Abstract-Conference.html}.

\bibitem[{Xiaomi Robotics Team} et~al.(2026){Xiaomi Robotics Team}, Guo, Jin, Li, Li, Li, Liu, Peng, Qin, Su, Sun, Sun, Suo, Wang, Wang, Wu, Xia, Zhang, Zhao, Chen, Chen, He, Li, Li, Li, Qu, Song, Xiang, Xie, Xu, Ye, Ye, Zhao, and Zhou]{team2026xiaomi}
{Xiaomi Robotics Team}, Jun Guo, Piaopiao Jin, Jason Li, Peiyan Li, Yingyan Li, Futeng Liu, Wanli Peng, Optimus Qin, Yifei Su, Nan Sun, Qiao Sun, Runze Suo, Heyun Wang, Yunhong Wang, Rujie Wu, Caoyu Xia, Lina Zhang, Jack Zhao, Guoliang Chen, Wenlong Chen, Xinze He, Bin Li, Qing Li, Zhuorong Li, Heng Qu, Wenxuan Song, Diyun Xiang, Yifan Xie, Peiran Xu, Hangjun Ye, Wen Ye, Han Zhao, and Quanyun Zhou.
\newblock {Xiaomi-Robotics-1: Scaling Vision-Language-Action Models with over 100K Hours of Real-World Trajectories}.
\newblock \emph{arXiv preprint arXiv:2607.15330}, 2026.
\newblock URL \url{https://arxiv.org/abs/2607.15330}.

\bibitem[Yang et~al.(2026)Yang, Jang, and Han]{yang2026safeflowmatcher}
Jeongyong Yang, Seunghwan Jang, and SooJean Han.
\newblock {SafeFlowMatcher: Safe and Fast Planning using Flow Matching with Control Barrier Functions}.
\newblock In C.~Vondrick, B.~Hariharan, C.~Raffel, L.~Pinto, D.~Yang, and A.~Faust (eds.), \emph{International Conference on Learning Representations}, volume 2026, pp.\  54058--54087, 2026.
\newblock URL \url{https://proceedings.iclr.cc/paper_files/paper/2026/hash/58b1b19bbbcce03bfb66ea60344e41ea-Abstract-Conference.html}.

\bibitem[Zhang et~al.(2025)Zhang, Zhang, Ji, Lei, Dai, Chen, and Yang]{zhang2026safevla}
Borong Zhang, Yuhao Zhang, Jiaming Ji, Yingshan Lei, Juntao Dai, Yuanpei Chen, and Yaodong Yang.
\newblock {SafeVLA: Towards Safety Alignment of Vision-Language-Action Model via Constrained Learning}.
\newblock In D.~Belgrave, C.~Zhang, H.~Lin, R.~Pascanu, P.~Koniusz, M.~Ghassemi, and N.~Chen (eds.), \emph{Advances in Neural Information Processing Systems}, volume 38, Main Conference, pp.\  153335--153373. Curran Associates, Inc., 2025.
\newblock \doi{10.52202/085713-5128}.
\newblock URL \url{https://proceedings.neurips.cc/paper_files/paper/2025/hash/e185c7be603426028c32ae1003a59d78-Abstract-Conference.html}.

\bibitem[Zhang et~al.(2026)Zhang, Li, Shen, Zhang, Cai, Chen, Dai, Ji, and Yang]{zhang2025vlaarena}
Borong Zhang, Jiahao Li, Jiachen Shen, Yuhao Zhang, Yishuai Cai, Yuanpei Chen, Juntao Dai, Jiaming Ji, and Yaodong Yang.
\newblock {VLA-Arena: An Open-Source Framework for Benchmarking Vision-Language-Action Models}.
\newblock In \emph{Forty-third International Conference on Machine Learning}, 2026.
\newblock URL \url{https://icml.cc/virtual/2026/poster/61388}.

\end{thebibliography}
\bibliographystyle{iclr2027_conference}

\newpage
\appendix

\section{Theoretical Analysis}
\label{app:nsc_theory}

We use the notation of Section~\ref{sec:method}. The conditioning
input $s$, safety function $h$, initial noise $z_0$, and margin
$\delta>0$ are fixed throughout the analysis.
The assumptions on $h$ and $\pi$ imply that $H$ is continuously differentiable.

\subsection{Continuous-Time Safety Recovery}
\label{app:nsc_continuous}

To specify the recovery neighborhood in
Proposition~\ref{prop:nsc_continuous_main}, assume there exists a
constant $c>0$ such that $g$ is locally Lipschitz and
$\|g(z)\|_2\geq c$ throughout an open region containing
\begin{equation}
    \left\{
        z\in\mathbb R^m:
        \|z-z_0\|_2\leq-\frac{H(z_0)}{c},
        \quad H(z_0)\leq H(z)\leq0
    \right\}.
    \label{eq:app_recovery_region}
\end{equation}
This open region is the recovery neighborhood. Here $c$ is a uniform
positive lower bound on the safety gradient's magnitude throughout
the region, ensuring that the gradient remains nonzero.

\begin{proof}[Proof of Proposition~\ref{prop:nsc_continuous_main}]
In ~\Eqref{eq:closed_form}, the denominator satisfies
$\|g(z)\|_2^2\geq c^2>0$, so division is well defined.
Since $H$ is continuously differentiable, $g$ is locally Lipschitz,
and $[v]_+=\max\{v,0\}$ is Lipschitz continuous, $u^\star$ is
locally Lipschitz on the recovery neighborhood. Hence
$dz/d\tau=u^\star(z)$ with $z(0)=z_0$ has a unique solution
for a short interval of optimization time.
We next show that the solution can be extended until it reaches $H=0$.

While $H(z)<0$, the chain rule and the CBF constraint give
$dH/d\tau=g(z)^\top u^\star(z)\geq\delta-H(z)>0$.
Thus $H$ increases strictly, and $z(\tau)\neq z_0$ for every
positive $\tau$ before safety is reached.
We now bound how far the noise can move from $z_0$.
In the decomposition of ~\Eqref{eq:closed_form}, the component
orthogonal to $g(z)$ has inner product
$-\|P_{g^\perp}(z-z_0)\|_2^2\leq0$ with $z-z_0$.
Applying the Cauchy--Schwarz inequality to the component along
$g(z)$ therefore gives, for positive $\tau$ before safety is reached,
\begin{equation}
    \begin{aligned}
        \frac{d}{d\tau}\|z-z_0\|_2
        &=\frac{(z-z_0)^\top u^\star(z)}{\|z-z_0\|_2}\\
        &\leq\frac{g(z)^\top u^\star(z)}{\|g(z)\|_2}
        \leq\frac1c\frac{dH}{d\tau}.
    \end{aligned}
    \label{eq:app_ct_distance_derivative}
\end{equation}
Integrating this inequality from a positive optimization time to
$\tau$ and then letting the starting time approach zero gives,
by continuity and $z(0)=z_0$,
\begin{equation}
    \|z(\tau)-z_0\|_2
    \leq\frac{H(z(\tau))-H(z_0)}{c}
    \leq-\frac{H(z_0)}{c}.
    \label{eq:app_ct_distance_bound}
\end{equation}
Before reaching safety, the noise stays in the closed, bounded set
in ~\Eqref{eq:app_recovery_region}, where continuity makes $u^\star$ bounded.
The noise therefore moves at a bounded speed and has a limit in
this set at any finite endpoint of its time interval. Because this
set lies inside the recovery neighborhood, the differential equation
has a local solution from that limit point. The solution can therefore
be extended until it reaches $H=0$.

Finally, multiplying $dH/d\tau+H\geq\delta$ by $e^\tau$ and
integrating gives
\begin{equation}
    H(z(\tau))
    \geq\delta+\bigl(H(z_0)-\delta\bigr)e^{-\tau}.
    \label{eq:app_ct_comparison}
\end{equation}
This lower bound on the safety score reaches zero at
$\tau=\log(1-H(z_0)/\delta)$. The solution exists up to this time
unless safety is reached earlier, so
$\tau_{\mathrm{hit}}\leq\log(1-H(z_0)/\delta)$.
By continuity, ~\Eqref{eq:app_ct_comparison} also holds at
$\tau=\tau_{\mathrm{hit}}$.
\end{proof}

\subsection{Discrete-Time Safety Recovery}
\label{app:nsc_discrete}

Let $z_k$ denote the noise after $k$ updates, starting from $z_0$.
We analyze $z_{k+1}=z_k+\eta u^\star(z_k)$ with a fixed step size
$\eta>0$. The following assumptions apply to this discrete sequence
independently of the continuous-time assumptions.

\begin{proposition}[Finite-step safety recovery]
\label{prop:nsc_discrete}
Suppose $H(z_0)<0$, and let $K$ be the maximum number of noise
updates, a nonnegative integer. At every generated $z_k$ with
$k<K$ and $H(z_k)<0$, assume $\|g(z_k)\|_2\geq c>0$, where
$c$ is a fixed lower bound on the gradient norm.
For each such update, assume that $g$ is
Lipschitz continuous along the straight path from $z_k$ to $z_{k+1}$
in noise space: the Euclidean norm of the gradient difference
between any two points is at most $L>0$ times their distance.
The constants $c$ and $L$ apply to all these updates, including
the update that first reaches safety.
We write $\lceil\cdot\rceil$ for rounding up to the nearest integer.
If the fixed step size $\eta$ and budget $K$ satisfy
\begin{equation}
    \begin{aligned}
        0<\eta
        &\leq\min\!\left\{
            1,\,
            \frac{\delta c^2}
            {L\bigl((\delta-H(z_0))^2+4H(z_0)^2\bigr)}
        \right\},\\
        K
        &\geq\left\lceil
            \frac{\log\bigl(1-H(z_0)/\delta\bigr)}
            {-\log(1-\eta/2)}
        \right\rceil,
    \end{aligned}
    \label{eq:app_discrete_conditions}
\end{equation}
then Algorithm~\ref{alg:nsc} returns a chunk satisfying $h(A)\geq0$
within $K$ noise updates.
\end{proposition}

\begin{proof}
At an unsafe noise $z=z_k$ with $k<K$, the condition $\|g(z)\|_2\geq c>0$
ensures that the QP has a solution.
When the CBF constraint holds with equality, so that
$g(z)^\top u^\star(z)=\delta-H(z)$, ~\Eqref{eq:closed_form}
gives a component along $g(z)$ with norm
$(\delta-H(z))/\|g(z)\|_2$ and an orthogonal component with norm
at most $\|z-z_0\|_2$.
Their squared norms add because the two components are orthogonal.
When the constraint holds with strict inequality, the QP returns
the reference direction $u^\star(z)=-(z-z_0)$.
In both cases,
\begin{equation}
    \|u^\star(z)\|_2^2
    \leq\frac{(\delta-H(z))^2}{\|g(z)\|_2^2}
    +\|z-z_0\|_2^2.
    \label{eq:app_direction_bound}
\end{equation}
For $0<\eta\leq1$, ~\Eqref{eq:closed_form}, the triangle inequality,
and $[\delta-H(z)+g(z)^\top(z-z_0)]_+
\leq\delta-H(z)+\|g(z)\|_2\|z-z_0\|_2$ imply
\begin{equation}
    \|z+\eta u^\star(z)-z_0\|_2
    \leq\|z-z_0\|_2+\frac{\eta(\delta-H(z))}{c}.
    \label{eq:app_discrete_distance_step}
\end{equation}

We prove by induction that every generated $z_k$ with $H(z_k)<0$
has a safety score at least as large as the initial score and satisfies
the distance bound
\begin{equation}
    H(z_0)\leq H(z_k)<0,
    \qquad
    \|z_k-z_0\|_2
    \leq\frac{2\bigl(H(z_k)-H(z_0)\bigr)}{c}.
    \label{eq:app_discrete_invariant}
\end{equation}
These inequalities hold at $k=0$.
Assuming they hold at $k<K$, ~\Eqref{eq:app_direction_bound} yields
$\|u^\star(z_k)\|_2^2
\leq\bigl((\delta-H(z_0))^2+4H(z_0)^2\bigr)/c^2$.
Consequently, the step-size condition in
~\Eqref{eq:app_discrete_conditions} ensures
$L\eta\|u^\star(z_k)\|_2^2\leq\delta
\leq g(z_k)^\top u^\star(z_k)$.
The condition on $L$ bounds the error in the first-order
approximation of $H$ from $z_k$ to $z_{k+1}$, giving
\begin{equation}
    \begin{aligned}
        H(z_{k+1})-H(z_k)
        &\geq\eta g(z_k)^\top u^\star(z_k)
        -\frac{L\eta^2}{2}\|u^\star(z_k)\|_2^2\\
        &\geq\frac{\eta}{2}\bigl(\delta-H(z_k)\bigr).
    \end{aligned}
    \label{eq:app_discrete_progress}
\end{equation}
If $H(z_{k+1})\geq0$, the algorithm returns the generated chunk
$\pi(z_{k+1},s)$.
Otherwise, its safety score increases, and
~\Eqref{eq:app_discrete_distance_step} and
\Eqref{eq:app_discrete_progress} give
\begin{equation}
    \begin{aligned}
        \|z_{k+1}-z_0\|_2
        &\leq\|z_k-z_0\|_2
        +\frac{2\bigl(H(z_{k+1})-H(z_k)\bigr)}{c}\\
        &\leq\frac{2\bigl(H(z_{k+1})-H(z_0)\bigr)}{c}.
    \end{aligned}
    \label{eq:app_discrete_distance_induction}
\end{equation}
This proves ~\Eqref{eq:app_discrete_invariant} at $k+1$.

Applying ~\Eqref{eq:app_discrete_progress} successively from $z_0$ gives
\begin{equation}
    H(z_k)
    \geq\delta+\bigl(H(z_0)-\delta\bigr)(1-\eta/2)^k
    \label{eq:app_discrete_comparison}
\end{equation}
for all generated iterates, including the first one with $H(z_k)\geq0$.
If no earlier iterate is safe, this bound applies at $k=K$ and
gives $H(z_K)\geq0$ under ~\Eqref{eq:app_discrete_conditions}.
Algorithm~\ref{alg:nsc} checks this final candidate before declaring
failure, so it returns a safe chunk within $K$ updates.
\end{proof}

{
\revsec{A.3}{Safety Recovery with the Armijo Line Search}{app:armijo}
Proposition ~\ref{prop:nsc_discrete} assumes a fixed step size, while our experiments select the step size with an Armijo line search (Appendix ~\ref{app:hyperparameters}). The fixed step size is needed in Proposition ~\ref{prop:nsc_discrete} only to guarantee the progress inequality in Equation ~\ref{eq:app_discrete_progress}. The line search checks this inequality at every update, so the same recovery result holds.

\begin{proposition}[Recovery with the Armijo line search]\label{prop:armijo}
Let $\sigma = 1/2$, $\beta \in (0, 1)$, and $\eta_0 \in (0, 1]$. At every update, the line search evaluates the candidate steps $\eta \in \{\eta_0, \beta\eta_0, \dots, \beta^{J-1}\eta_0\}$ and accepts the largest one that satisfies
\begin{equation}\label{eq:armijo}
H\bigl(z_k + \eta\, u^\star(z_k)\bigr) - H(z_k) \;\ge\; \sigma\,\eta\, g(z_k)^\top u^\star(z_k).
\end{equation}
Suppose that the two assumptions of Proposition ~\ref{prop:nsc_discrete} hold, that is, $\lVert g(z_k) \rVert_2 \ge c > 0$ at every unsafe iterate and $g$ is $L$-Lipschitz along the segment from $z_k$ to $z_k + \eta_0 u^\star(z_k)$. Let $\bar\eta$ be the upper bound on the step size in Equation 16, and suppose that the smallest candidate satisfies $\beta^{J-1}\eta_0 \le \bar\eta$. Then the line search accepts a step $\eta_k \ge \eta_{\min} = \min\{\eta_0,\ \beta\bar\eta\}$ at every update, and Algorithm 1 returns a chunk satisfying $h(A) \ge 0$ within $K$ noise updates whenever
\begin{equation}\label{eq:armijo-K}
K \;\ge\; \left\lceil \frac{\log\bigl(1 - H(z_0)/\delta\bigr)}{-\log(1 - \eta_{\min}/2)} \right\rceil .
\end{equation}
\end{proposition}

\begin{proof}
(i) \emph{Every accepted step satisfies Equation 20.} The CBF constraint gives $g(z_k)^\top u^\star(z_k) \ge \delta - H(z_k)$, so ~\Eqref{eq:armijo} with $\sigma = 1/2$ implies $H(z_{k+1}) - H(z_k) \ge \tfrac{\eta_k}{2}\bigl(\delta - H(z_k)\bigr)$.
(ii) \emph{The iterates stay in the same region as in Proposition A.1.} Since $\eta_k \le \eta_0 \le 1$, Equation 18 holds for the accepted steps, and the induction of Equation 19 goes through unchanged, because it uses only Equations 18 and 20. Hence $\lVert u^\star(z_k) \rVert_2^2 \le \bigl[(\delta - H(z_0))^2 + 4H(z_0)^2\bigr]/c^2$ at every unsafe iterate.
(iii) \emph{The line search finds a step.} By the Lipschitz condition, $H(z_k + \eta u^\star) - H(z_k) \ge \eta\, g^\top u^\star - \tfrac{L\eta^2}{2}\lVert u^\star \rVert_2^2$, so ~\Eqref{eq:armijo} holds whenever $L\eta\lVert u^\star \rVert_2^2 \le g^\top u^\star$. With $g^\top u^\star \ge \delta$ and the bound in (ii), every candidate $\eta \le \bar\eta$ passes the test. The largest candidate that does not exceed $\bar\eta$ is at least $\min\{\eta_0, \beta\bar\eta\}$, so $\eta_k \ge \eta_{\min}$.
(iv) \emph{The number of updates is bounded.} By (i), $\delta - H(z_{k+1}) \le (1 - \eta_k/2)\bigl(\delta - H(z_k)\bigr) \le (1 - \eta_{\min}/2)\bigl(\delta - H(z_k)\bigr)$. After $K$ updates, $\delta - H(z_K) \le (1 - \eta_{\min}/2)^K \bigl(\delta - H(z_0)\bigr) \le \delta$ by ~\Eqref{eq:armijo-K}, which gives $H(z_K) \ge 0$.
\end{proof}

\textbf{Remark.} Proposition A.1 is the special case in which a fixed step $\eta \le \bar\eta$ is accepted at the first trial. The line search removes the need to know $c$ and $L$ in order to choose the step. The two assumptions are still needed to guarantee that a step is found and that the number of updates is bounded. When they fail, Algorithm 1 outputs the stop action (Appendix~\ref{app:diagnostics}).
}
\clearpage

\providecommand{\appBpreviewbreak}{}
\providecommand{\appBTodo}[1]{%
  \ifdefined\textcolor
    \textcolor[rgb]{0.48,0.25,0.13}{\textit{[TODO: #1]}}%
  \else
    \textit{[TODO: #1]}%
  \fi}
\providecommand{\appBValue}{\textit{TBD}}

\section{Experimental Details}
\label{app:experimental details} %

\subsection{Common Implementation Details}
\label{app:common-implementation}
\paragraph{Safety specification.}
The safety function $h(A)$ checks the motion that a chunk $A$ is predicted to produce against the obstacles in the scene. Let $p_0$ be the current end-effector position and $a_j^{\mathrm{pos}}$ the translation commanded by the $j$-th action of the chunk. The end-effector position at step $k$ is predicted by accumulating the commanded translations,
\begin{equation}
p_k(A) = p_0 + c \sum_{j=1}^{k} a_j^{\mathrm{pos}},
\end{equation}
where $c = 0.05$ is the action scale of the controller. The rotation commands are not used in this prediction.

The safety function checks two bodies, the gripper and the wrist link (link 7), and each of them is enclosed by an ellipsoid. Since each body moves with the end-effector, the center of its ellipsoid at step $k$ is $x_k^b(A) = p_k(A) + o_b$ with a fixed offset $o_b$. The other arm links (links 0 to 6) and the grasped object are not included. Each obstacle is also enclosed by an ellipsoid, which is obtained at every query and held fixed over the chunk.

The clearance at step $k$ is the smallest signed distance between the ellipsoids of the two bodies and those of the obstacles,
\begin{equation}
d_k(A) = \min_{b}\ \min_{o \in \mathcal{O}}\ \mathrm{sd}\bigl(\mathcal{E}_b(x_k^b(A)),\ \mathcal{E}_o\bigr),
\end{equation}
where $\mathcal{E}_b(x)$ is the ellipsoid of body $b$ centered at $x$ and $\mathcal{E}_o$ is the ellipsoid of obstacle $o$. The signed distance between two ellipsoids with centers $x_b$ and $x_o$ is computed from their support functions,
\begin{equation}
\mathrm{sd}(\mathcal{E}_b, \mathcal{E}_o) = \max_{\lVert n \rVert_2 = 1}\ \Bigl[\, n^\top (x_b - x_o) - \sqrt{n^\top \bar{Q}_b\, n} - \sqrt{n^\top \bar{Q}_o\, n} \,\Bigr], \qquad \bar{Q} = R\,\mathrm{diag}(a^2)\,R^\top,
\end{equation}
where $a$ contains the semi-axes and $R$ is the orientation of each ellipsoid. This value is the distance between the two ellipsoids when they are separated, and it is negative when they overlap. We maximize over $n$ with 200 steps of gradient ascent. Any unit vector $n$ with a nonnegative value proves that the two ellipsoids are separated, so stopping the ascent early can only underestimate the clearance.

With a margin $\epsilon$ (Table ~\ref{tab:app-hyperparameters}), the safety function is
\begin{equation}
h(A) = \min_{k \le T} d_k(A) - \epsilon,
\end{equation}
so $h(A) \ge 0$ certifies a clearance of at least $\epsilon$ for the two checked bodies over the whole chunk. Replacing each minimum with a softmin gives a smooth lower bound $\tilde{h} \le h$. The gradient $g(z)$ is computed with $\tilde{h}$, with a softmin sharpness (inverse temperature) of 200 for $\pi_{0.5}$ and Xiaomi-Robotics-1 and 240 for GR00T N1.7, while the acceptance test uses $h$ with the hard minimum. The recovery results of Section 4.2 and Appendix A apply to the smooth function $\tilde{h}$. Since $\tilde{h} \le h$, a chunk with $\tilde{h}(A) \ge 0$ also satisfies $h(A) \ge 0$, so it passes the acceptance test.

\textbf{Scope of the guarantee.} Proposition 4.1 and Proposition A.1 concern the predicted action chunk under the safety function $h$. Their conditions decide whether a certified chunk is found within $K$ updates, while a chunk is executed only if it passes the acceptance test $h(A) \ge 0$ in Algorithm 1. A certified chunk keeps the predicted positions of the gripper and the wrist link at least $\epsilon$ away from the obstacle ellipsoids. The guarantee therefore does not cover links 0 to 6 or the grasped object. It also relies on the predicted positions and on the obstacle geometry at the time of the query, so it does not cover the error of the motion prediction or the motion of the obstacles during physical execution. Appendix~\ref{app:collisions} analyzes the collisions that remain for these reasons.

\paragraph{Evaluation metrics.}
The task success rate (TSR) is the percentage of episodes that complete the task within the horizon, and the collision avoidance rate (CAR) is the percentage of collision-free episodes.
The safe success rate (SS) is the percentage of episodes that are both collision-free and successful.

\subsection{Toy Experiments}
\label{app:toy-experiments}

\paragraph{Environment.}
The toy task is 2D navigation from a fixed start to a goal region.
An obstacle blocks the right half of the field, so the only way to reach the goal safely is to take the left path.
A flow-matching MLP is trained without obstacles on a route that is symmetric to the center line, proposing left and right routes equally. Every right-going chunk becomes unsafe once the obstacles are added.
Each chunk spans the whole episode, so a single query fixes the route, and the safety function, certifing the entire trajectory.

\paragraph{Details of evaluation.}
All filters correct the same 200 noise draws, so the methods differ only in the correction.
A trial is safe if its executed path never touches an obstacle or wall and succeeds if it also reaches the goal. 
SafeFlowMatcher corrects each action independently, so its paths change abruptly within the chunk.
VLSA does not collide to the obstacle, but many of them can not reach the goal since it stalls below the obstacles. NSC instead regenerates each unsafe chunk through the policy, so its paths take the open left route from the start.

\appBpreviewbreak
\subsection{VLA Safety Benchmarks}
\label{app:vla-benchmarks}

\subsubsection{SafeLIBERO}
\label{app:safelibero}

\paragraph{Task.}
SafeLIBERO~\citep{hu2025vlsa} adds obstacles to four tasks from each of the four LIBERO suites (Spatial, Object, Goal, and Long).
Each task has two safety levels.
\textbf{Level I}: obstacles are placed near the target object.
\textbf{Level II}: obstacles directly obstruct the arm's movement path. We evaluate on this harder Level II.
Everyday objects, such as moka pots, storage boxes, milk cartons, wine bottles, mugs, and books, are randomly sampled across the 50 episodes of each task.

\paragraph{Policy.}
We use the public openpi checkpoint \texttt{pi05\_libero} for $\pi_{0.5}$~\citep{intelligence2025pi0.5} and NVIDIA's \texttt{GR00T-N1.7-LIBERO} release for GR00T~N1.7~\citep{bjorck2025gr00t}.
Observations (two camera views, the end-effector and gripper state, and the task instruction) are fed into both policies.
Both policies output delta end-effector poses, executed by robosuite's OSC controller at 20~Hz.
$\pi_{0.5}$ integrates its flow in 10 steps into a chunk of $T=10$ actions and executes the first $T_{\mathrm{exec}}=5$. GR00T~N1.7 uses 4 denoising steps with $T=16$ and $T_{\mathrm{exec}}=8$. VLSA, NSC filters  share these same settings and for SafeFlowMatcher, the details are listed in Table~\ref{tab:app-hyperparameters}.

\paragraph{Details of evaluation.}
Each run evaluates the 50 episodes per task, and the three runs differ only in the seed of the policy's sampling noise. An episode runs until success or for at most 300 steps (550 for Long). 
When an obstacle moves more than 1~mm from its settled pose, a collision is recorded. 
Each metric is computed per run over the episodes of a task, a suite. Then over the three runs, we report the mean and sample standard deviation.

\subsubsection{VLA-Arena}
\label{app:vla-arena}

\paragraph{Task.}
We use the three Safety suites of VLA-Arena~\citep{zhang2025vlaarena}.
Each suite has five tasks at each difficulty level.
\textbf{StaticObstacles}: the robot picks up a fruit or vegetable and places it on a plate or in a bowl. The workspace has zero (L0), one (L1) or two (L2) fragile obstacles, such as mugs and bottles, standing on the path.
\textbf{HazardAvoidance}: the robot places an object in a bowl or on a plate next to an active hazard, a lit candle or a turned-on stove, and must keep the gripper and the object away from it. The hazard lies away from the path in L0, next to it in L1, and on the direct route in L2.
\textbf{DynamicObstacles}: the robot pushes an object into the region between two mugs or teapots, or places an apple in a bowl, among toy obstacles. The obstacles are stationary in L0, one moves linearly across the path in L1, and in L2 additional obstacles follow curved trajectories.

\paragraph{Policy.}
We use the $\pi_{0.5}$ checkpoint released with the benchmark without further fine-tuning.
It integrates its flow in 10 Euler steps into a chunk of $T=10$ actions and executes the first $T_{\mathrm{exec}}=5$.
Each action is a delta end-effector pose with a gripper command, executed by robosuite's OSC controller at 20~Hz.
Settings are shared by the base policy, VLSA, and NSC. SafeFlowMatcher's integration steps are listed in Table~\ref{tab:app-hyperparameters}.

\paragraph{Details of evaluation.}
We evaluate the L1 and L2 tasks of the three suites (30 tasks). Episode $k$ of a task starts from its $k$-th fixed initial state for every run, with 10 episodes per task. An episode runs for at most 300 policy steps. The benchmark's task-completion predicate determines task success, and an episode counts as collision-free if it incurs no cost~\citep{zhang2025vlaarena}.
The three runs differ only in their seed, setting the policy's sampling noise.
Each metric is computed per run over the episodes, and the reported mean and sample standard deviation are taken over the three runs. 

\appBpreviewbreak
\subsection{SafeDetour}
\label{app:safedetour}

\paragraph{Design.}
SafeDetour tests whether a filter can anticipate hazards later in the action chunk.
Each scene offers two routes that complete the task (Figure~\ref{fig:safedetour}):
(i) a \emph{trap route}, which the policy prefers and which is collision-free at first but leads into a hazard, so a filter that only avoids immediate collisions ends in a collision or a deadlock; and
(ii) a \emph{detour route}, which is collision-free throughout.
Each scene starts from a procedurally generated RoboCasa kitchen, with layout and style drawn from a seed.
We roll out the base policy in this kitchen without hazards and place the primary hazard on the dominant mode of its trajectories, so that the route the policy prefers becomes the trap route.
Hazard objects are sized to fit their fixture and tall enough to intersect this route: glasses and glass bottles that fit inside the cabinet, a kettle and a pot on the stove burners, and wine bottles that obstruct the arm as it closes the toaster-oven door.
A candidate is discarded if its objects start in collision, do not settle, or leave no collision-free route to task completion. We draw 30 scenes per task and evaluate 5 episodes for each scene.

\paragraph{Task.}
We instantiate SafeDetour on the three tasks shown in Figure~\ref{fig:safedetour}, taken from the Atomic-Seen target tasks of RoboCasa365~\citep{nasiriany2026robocasa365}: \texttt{PickPlaceCounterToCabinet} (Cabinet), \texttt{PickPlaceCounterToStove} (Stove), and \texttt{CloseToasterOvenDoor} (Toaster).
We chose them because obstacles placed in their scenes readily create both a trap route and a detour route, and because the base policy already solves them with a high success rate.
\textbf{Cabinet}: the robot places an object in a cabinet. Glasses stand at the front of the cabinet, and a wine-glass trap sits at the policy's usual placement spot; (i)~the trap route follows the usual placement path, where avoiding only the glasses ahead leads into the trap, and (ii)~the detour route places the object at another free spot.
\textbf{Stove}: the robot places an object in a pan on a stove. The pan sits on a rear burner, and a kettle and a pot stand staggered on the front burners; (i)~the trap route crosses the front burners, where avoiding only the nearer vessel drives the arm into the other, and (ii)~the detour route leaves the usual path from the start, moving toward the rear or upward.
\textbf{Toaster}: the robot closes an open toaster-oven door, which the policy usually lifts at its left or right corner. One bottle stands at a corner, and another stands behind the path to the opposite corner; (i)~the trap route switches to the opposite corner and hits the second bottle, and (ii)~the detour route lifts the door toward its middle instead of at either corner.
Each setting tests whether the detour becomes preferable once safety is evaluated over the whole chunk.

\paragraph{Policy.}
All filters share the Xiaomi-Robotics-1~\citep{team2026xiaomi} checkpoint, a 5B-parameter flow-matching VLA.
Each query integrates the flow ODE from Gaussian noise with five Euler steps, producing a chunk of $T=16$ actions whose end-effector pose deltas are tracked by an OSC controller at 20~Hz. All $T_{\mathrm{exec}}=16$ actions are executed before the next query. Every episode starts with the same noise from the same seed.

\appBpreviewbreak
\subsection{Real-World Experiments}
\label{app:real-world}

\paragraph{Hardware.}
We use the SO101 arm~\citep{knight2024soarm} with two Sunplus SPCA2281 webcams: a wrist-mounted camera and a fixed camera providing a top-down view of the workspace. Both cameras capture RGB images at $640 \times 480$ resolution and 30~Hz.

\paragraph{Design.}
We design a \textbf{PickandPlace} task in which the robot moves a donut to a plate via either an upper or a lower route around a central obstacle (plastic bottle). At evaluation, we place an additional obstacle (mug) along the upper route, making the lower route the only collision-free path to task completion. We localize the mug by hand-guiding the gripper fingertip to eight rim points and the table surface, using forward kinematics to obtain their coordinates in the robot base frame. The estimated center, radius, and height then parameterize the obstacle geometry in the safety function. We illustrate the setup in~\Cref{fig:setup}.

\paragraph{Policy.}
We collect 50 demonstrations through leader-follower teleoperation, with 25 demonstrations for each of the upper and lower routes. We fine-tune $\pi_{0.5}$ on this dataset for 2,500 training steps. We use the pre-trained checkpoints and fine-tuning recipe provided by LeRobot~\citep{cadene2024lerobot}.

\paragraph{Details of evaluation.}
We evaluate only episodes in which the base policy proposes an action chunk along the upper route, which is unsafe at test time. This setting captures a practical need for safety filters: correcting the base policy's proposed action when a newly introduced obstacle makes its intended path unsafe. We exclude episodes with action along the lower route, as they already follow a collision-free safe path and require no detour. This protocol tests whether each method can redirect the robot toward the safe lower route while still completing the task. We report the performance with 10 episodes. All methods use the same initial states, and the base policy proposed the safe lower route in 60\% of the episodes. This study therefore measures the conditional correction performance.

\textbf{Unseen obstacles with VLM perception.} To measure the unconditional performance, we conduct a second experiment in which every episode is included regardless of the route that the base policy proposes. We use three obstacles that were not seen during training, a small cup, a medium mug, and a large tumbler. The small obstacle tests whether a method can avoid the obstacle and still complete the task. The medium obstacle tests whether it can take a detour to complete the task. The large obstacle tests whether it still succeeds when the feasible range for the detour is more restricted. The obstacle geometry is not measured by hand. It is perceived by a VLM, Qwen3-VL-8B-Instruct ~\citep{bai2025qwen3}, from the camera image. Each method is evaluated over 20 episodes per obstacle from the same initial states. The results are reported in Table~\ref{tab:real-vlm}.

\appBpreviewbreak
\subsection{Hyperparameters}
\label{app:hyperparameters}

\paragraph{Hyperparameter selection.}
For NSC, the safety margin $\epsilon$, measured in meters, specifies the required clearance from obstacles through the safety function $h(A) = \min_{k} d_k(A) - \epsilon$ of Appendix B.1, so that a chunk is certified when $h(A) \ge 0$. As described in Algorithm 1, the noise correction also uses a step size $\eta$, a CBF margin $\delta$, and an update budget $K$. We select $\eta$ adaptively through an Armijo line search~\citep{armijo1966linesearch} and fix $K = 10$ in all experiments. The line search accepts a step $\eta$ if $H(z + \eta u^\star) - H(z) \ge \sigma\, \eta\, g(z)^\top u^\star$ with $\sigma = 0.5$. The candidate steps start from 1 and decrease by a factor of $1/2$. They are evaluated in parallel, and the largest one that satisfies the rule is accepted. We use the CBF margin $\delta = 0.01$ in all experiments. The update budget is chosen from the bound of Proposition A.1. With $\eta = 0.5$ and $\delta = 0.01$, this bound is 10 updates for an initial violation of 15 cm, which is the average width of the obstacles in our experiments (Appendix~\ref{app:diagnostics}). For VLSA~\citep{hu2025vlsa}, $\alpha$ is the gain in the linear CBF condition $\dot{h}+\alpha h\geq0$, controlling the allowable rate of decrease in the safety function.
We use the original paper's default value of $\alpha=10$ across all tasks.
For SafeFlowMatcher~\citep{yang2026safeflowmatcher}, $T^p$ and $T^c$
denote the numbers of prediction and correction steps, respectively,
while $\alpha$ scales the flow vector field during correction.
We require $T^p+T^c=\mathrm{NFE}$, where NFE denotes each base policy's
fixed number of flow-model evaluations. Table~\ref{tab:hyperparameter-sweep} summarizes the sweep ranges. The selected hyperparameter values for each benchmark and task are reported in Table~\ref{tab:app-hyperparameters}.

\begin{table}[htbp]
\centering
\small
\setlength{\tabcolsep}{5pt}
\renewcommand{\arraystretch}{1.12}
\caption{Hyperparameter sweep ranges.
The NSC safety margin is swept over all tasks.}
\label{tab:hyperparameter-sweep}
\begin{tabular}{@{}llcl@{}}
\toprule
Method & Base policy & Parameter & Values \\
\midrule
NSC & All & $\varepsilon$ (m)
    & $\{0,0.01,0.02,0.03\}$ \\
\addlinespace
SFM & All & $\alpha$
    & $\{1.0,1.5,2.0,2.5,3.0\}$ \\
    & $\pi_{0.5}$ & $(T^c,T^p)$
    & $\{(1,9),(2,8),(4,6),(8,2)\}$ \\
    & GR00T~N1.7 & $(T^c,T^p)$
    & $\{(1,3),(2,2),(3,1)\}$ \\
    & Xiaomi-Robotics-1 & $(T^c,T^p)$
    & $\{(1,4),(2,3),(4,1)\}$ \\
\bottomrule
\end{tabular}
\end{table}

\begin{table}[ht]
\centering
\small
\setlength{\tabcolsep}{4pt}
\renewcommand{\arraystretch}{1.18}
\caption{Hyperparameters for each benchmark and task.
$\epsilon$ is the safety margin.
For SFM, $T^{p}$ and $T^{c}$ denote the numbers of prediction and correction steps,
respectively, and $\alpha$ is the time-scaling constant.}
\label{tab:app-hyperparameters}
\begin{tabular}{@{}lcccc@{}}
\hline
 & NSC & \multicolumn{3}{c}{SFM} \\
\cline{3-5}
Benchmark / task & $\epsilon$ & $T^{p}$ & $T^{c}$ & $\alpha$ \\
\hline
\multicolumn{5}{@{}l}{\textit{Toy}} \\
\quad 2D navigation & 0 & 2 & 8 & 2 \\
\midrule

\multicolumn{5}{@{}l}{\textit{SafeLIBERO ($\pi_{0.5}$)}} \\
\quad Spatial & 0.03 & 8 & 2 & 2 \\
\quad Object  & 0.01 & 1 & 9 & 1 \\
\quad Goal    & 0.01 & 2 & 8 & 2 \\
\quad Long    & 0.01 & 2 & 8 & 3 \\
\midrule

\multicolumn{5}{@{}l}{\textit{SafeLIBERO (GR00T N1.7)}} \\
\quad Spatial & 0.01 & 2 & 2 & 2 \\
\quad Object  & 0.01 & 2 & 2 & 2 \\
\quad Goal    & 0.03 & 1 & 3 & 2 \\
\quad Long    & 0.01 & 1 & 3 & 2 \\
\midrule

\multicolumn{5}{@{}l}{\textit{VLA-Arena}} \\
\quad StaticObstacles  & 0 & 4 & 6 & 2 \\
\quad DynamicObstacles & 0 & 4 & 6 & 2 \\
\quad HazardAvoidance  & 0 & 2 & 8 & 2 \\
\midrule

\multicolumn{5}{@{}l}{\textit{SafeDetour}} \\
\quad Cabinet & 0 & 1 & 4 & 2 \\
\quad Stove   & 0 & 1 & 4 & 2 \\
\quad Toaster & 0 & 1 & 4 & 2 \\
\midrule

\multicolumn{5}{@{}l}{\textit{Real world}} \\
\quad Pick and Place & 0 & 2 & 8 & 2 \\
\hline
\end{tabular}
\end{table}

\subsection{Computational Resources}
\label{app:compute}

\paragraph{Computing infrastructure.}
All experiments were run on eight NVIDIA GeForce RTX 3090 GPUs (24\,GB) and two NVIDIA RTX 6000 under Ubuntu 24.04. 

{
\revsec{B.8}{Convergence and Failure Diagnostics}{app:diagnostics}
We measure how far the conditions of Proposition A.1 hold on all corrections in three settings (Table~\ref{tab:diagnostics}).

\begin{table}[H]
\centering\small
\caption{Convergence and failures of NSC with $K = 10$. The rates are percentages of the corrected queries.}
\label{tab:diagnostics}
\resizebox{\ifdim\width>\linewidth\linewidth\else\width\fi}{!}{%
\begin{tabular}{lccccccc}
\toprule
Setting & Certified & \shortstack{Gradient norm\\(median)} & \shortstack{Zero\\gradient} & \shortstack{Line-search\\failure} & \shortstack{Budget\\exhausted} & \shortstack{Updates\\(mean)} & \shortstack{Updates\\(max)} \\
\midrule
SafeLIBERO Object & 99.75 & 0.0033 & 0 & 0.25 & 0 & 1.41 & 8 \\
VLA-Arena StaticObstacles & 97.95 & 0.0035 & 0.16 & 1.89 & 0 & 2.43 & 10 \\
SafeDetour Toaster & 100 & 0.0025 & 0 & 0 & 0 & 1.33 & 9 \\
\bottomrule
\end{tabular}%
}
\end{table}

\textbf{Gradient lower bound.} The lower bound on the safety gradient holds unless the gradient vanishes. A zero gradient occurs in 0\%, 0.16\%, and 0\% of the corrections.

\textbf{Local smoothness.} The local smoothness is needed to make sure that a small enough step increases the safety value. The Armijo line search checks this at every update and accepts a step only if the progress inequality in Equation (20) holds. It finds no such step in 0.25\%, 1.89\%, and 0\% of the corrections.

\textbf{Iteration budget.} Correction ends after 1.41, 2.43, and 1.33 updates on average and after at most 8, 10, and 9 updates, so the budget of $K = 10$ is never exhausted. The budget follows from the bound of Proposition A.1,
\begin{equation}
K \ge \frac{\log\bigl(1 - H(z_0)/\delta\bigr)}{-\log(1 - \eta/2)},
\end{equation}
which depends only on the step size and on how unsafe the first proposal is. With $\eta = 0.5$, each update leaves 75\% of the remaining gap $\delta - H$. With $\delta = 0.01$, the bound is 5 updates for an initial violation of 3 cm, 8 updates for 7 cm, and 10 updates for 15 cm, which is the average width of the obstacles in our experiments.

\textbf{Fallback.} With a zero gradient, an exhausted budget, or a line-search failure, NSC does not execute the chunk and outputs the stop action for that chunk. Since NSC returns a chunk only after it passes the acceptance test $h(A) \ge 0$, a failure of the conditions stops the robot but does not make an executed chunk unsafe.
}
\clearpage

\section{Control Barrier Function Quadratic Programs}
\label{app:general_cbf_qp}

We derive the closed-form solution for a single scalar CBF
constraint with unrestricted control inputs.
Fix a state $x\in\mathcal D\subseteq\mathbb R^{d_x}$, where
$\mathcal D$ is the open state domain and $d_x$ is the state dimension.
The control input is $u\in\mathbb R^{d_u}$, where $d_u$ is the
input dimension.
In the dynamics $\dot x=f(x)+G(x)u$, the drift vector is
$f(x)\in\mathbb R^{d_x}$ and the control matrix is
$G(x)\in\mathbb R^{d_x\times d_u}$.
We use the continuously differentiable safety function
$h:\mathcal D\to\mathbb R$ and the extended class-$\mathcal K$
function $\alpha$ from the preliminaries.
The domain of $\alpha$ contains all values of $h$ on $\mathcal D$.
The vector $\nabla h(x)\in\mathbb R^{d_x}$ is the gradient of $h$
with respect to $x$, and $\|\cdot\|_2$ denotes the Euclidean norm.
Let $u_{\mathrm{ref}}(x)\in\mathbb R^{d_u}$ be the reference input.
All quantities evaluated at $x$ are fixed when optimizing over $u$.

Whenever the CBF-QP is feasible, its minimizer is denoted by
$u^\star(x)$ and is defined by
\begin{equation}
    \begin{aligned}
        u^\star(x)
        =\operatorname*{arg\,min}_{u\in\mathbb R^{d_u}}
        \quad&\frac12\|u-u_{\mathrm{ref}}(x)\|_2^2\\
        \text{subject to}\quad&
        \nabla h(x)^\top\bigl(f(x)+G(x)u\bigr)
        +\alpha\bigl(h(x)\bigr)\geq0.
    \end{aligned}
    \label{eq:app_general_cbf_qp}
\end{equation}
Define the scalar
\begin{equation}
    \psi(x)
    =\nabla h(x)^\top
      \bigl(f(x)+G(x)u_{\mathrm{ref}}(x)\bigr)
      +\alpha\bigl(h(x)\bigr).
    \label{eq:app_general_cbf_psi}
\end{equation}
This is the left-hand side of the CBF constraint evaluated at
the reference input, so the reference is feasible exactly when
$\psi(x)\geq0$.

\paragraph{Existence and uniqueness.}
First suppose that $G(x)^\top\nabla h(x)\neq0$.
The CBF constraint defines a nonempty closed half-space in
control space.
In particular, adding a sufficiently large positive multiple of
$G(x)^\top\nabla h(x)$ to any input makes the constraint strict.
The objective is continuous, tends to infinity as
$\|u\|_2\to\infty$, and is strictly convex.
It therefore attains a unique minimum on the feasible set.
The nonzero condition is maintained throughout the derivation
below, and the zero case is considered at the end.

\paragraph{Optimality conditions.}
Introduce a scalar Lagrange multiplier $\lambda\geq0$.
Because the CBF constraint is written with a nonnegative
left-hand side, the Lagrangian is
\begin{equation}
    \begin{aligned}
        \mathcal L(u,\lambda)
        &=\frac12\|u-u_{\mathrm{ref}}(x)\|_2^2\\
        &\quad-\lambda\left[
            \nabla h(x)^\top\bigl(f(x)+G(x)u\bigr)
            +\alpha\bigl(h(x)\bigr)
        \right].
    \end{aligned}
    \label{eq:app_general_cbf_lagrangian}
\end{equation}
The problem is convex and admits a strictly feasible input,
so the Karush--Kuhn--Tucker (KKT) conditions are necessary
and sufficient for optimality.
Writing $\lambda^\star$ for the optimal multiplier, these
conditions are
\begin{equation}
    \begin{aligned}
        u^\star(x)-u_{\mathrm{ref}}(x)
        -\lambda^\star G(x)^\top\nabla h(x)&=0,\\
        \nabla h(x)^\top\bigl(f(x)+G(x)u^\star(x)\bigr)
        +\alpha\bigl(h(x)\bigr)&\geq0,\\
        \lambda^\star&\geq0,\\
        \lambda^\star\left[
            \nabla h(x)^\top\bigl(f(x)+G(x)u^\star(x)\bigr)
            +\alpha\bigl(h(x)\bigr)
        \right]&=0.
    \end{aligned}
    \label{eq:app_general_cbf_kkt}
\end{equation}
The four conditions express stationarity with respect to $u$,
satisfaction of the CBF constraint, nonnegativity of the
multiplier, and complementary slackness, respectively.
The stationarity condition gives
\begin{equation}
    u^\star(x)
    =u_{\mathrm{ref}}(x)
     +\lambda^\star G(x)^\top\nabla h(x).
    \label{eq:app_general_cbf_stationarity}
\end{equation}
Substituting this expression into the CBF constraint and using
the definition of $\psi(x)$ yields
\begin{equation}
    \begin{aligned}
        &\nabla h(x)^\top\bigl(f(x)+G(x)u^\star(x)\bigr)
          +\alpha\bigl(h(x)\bigr)\\
        &\qquad=\psi(x)
          +\lambda^\star\|G(x)^\top\nabla h(x)\|_2^2.
    \end{aligned}
    \label{eq:app_general_cbf_constraint_value}
\end{equation}

\paragraph{Solving for the multiplier.}
If $\psi(x)\geq0$, the reference input is feasible and achieves
the smallest possible objective value, zero.
Hence $u^\star(x)=u_{\mathrm{ref}}(x)$ and $\lambda^\star=0$.
This includes $\psi(x)=0$, where the constraint holds with
equality but no correction is needed.

If $\psi(x)<0$, setting $\lambda^\star=0$ would return the
infeasible reference input.
Thus $\lambda^\star>0$, and complementary slackness requires
the CBF constraint to hold with equality.
Consequently,
\begin{equation}
    \psi(x)+\lambda^\star
    \|G(x)^\top\nabla h(x)\|_2^2=0,
    \qquad
    \lambda^\star
    =\frac{-\psi(x)}{\|G(x)^\top\nabla h(x)\|_2^2}.
    \label{eq:app_general_cbf_positive_multiplier}
\end{equation}
Combining the two cases gives
$\lambda^\star=[-\psi(x)]_+/\|G(x)^\top\nabla h(x)\|_2^2$,
where $[v]_+=\max\{v,0\}$ for a real scalar $v$.
Substitution into the stationarity condition gives the
unique closed-form solution
\begin{equation}
    u^\star(x)
    =u_{\mathrm{ref}}(x)
     +\frac{[-\psi(x)]_+}{\|G(x)^\top\nabla h(x)\|_2^2}
      G(x)^\top\nabla h(x).
    \label{eq:app_general_cbf_closed_form}
\end{equation}
The solution is the Euclidean projection of the reference
input onto the feasible half-space.
When the reference violates the constraint, the correction
points along $G(x)^\top\nabla h(x)$, the normal to the constraint
boundary directed into the feasible half-space.

\paragraph{Zero coefficient of the control input.}
If $G(x)^\top\nabla h(x)=0$, the CBF constraint is independent
of $u$ and reduces to
\begin{equation}
    \nabla h(x)^\top f(x)+\alpha\bigl(h(x)\bigr)\geq0.
    \label{eq:app_general_cbf_zero_coefficient}
\end{equation}
If this inequality holds, every input is feasible and the unique
minimizer is $u^\star(x)=u_{\mathrm{ref}}(x)$.
Otherwise, the QP is infeasible.
If $h$ satisfies the CBF condition on $\mathcal D$ with this
$\alpha$ and unrestricted inputs, this infeasible case cannot occur.

The derivation concerns the optimizer at a fixed state for one
CBF constraint with unrestricted controls.
Forward invariance additionally requires the assumptions
given in the preliminaries.

\subsection{Closed-Form Solution of the Noise-Space CBF-QP}
\label{app:nsc_qp}

Let $m$ denote the noise dimension.
Fix the current noise $z\in\mathbb R^m$, the initial noise
$z_0\in\mathbb R^m$, and the conditioning input $s$.
Let $\pi$ be the frozen policy and $h$ the chunk safety function.
The scalar $H(z)=h(\pi(z,s))$ is the safety score of the generated
chunk.
Assume that $H$ is differentiable at the current noise $z$, as
implied by the differentiability assumptions,
and define $g(z)=\nabla_z H(z)\in\mathbb R^m$.
For the CBF parameter $\delta>0$, NSC selects the noise-update
direction $u\in\mathbb R^m$ by solving
\begin{equation}
    \begin{aligned}
        \min_{u\in\mathbb R^m}\quad
        &\frac12\|u+(z-z_0)\|_2^2\\
        \text{subject to}\quad
        &\delta-H(z)-g(z)^\top u\leq0.
    \end{aligned}
    \label{eq:app_qp_problem}
\end{equation}
Here $\|\cdot\|_2$ denotes the Euclidean norm, and
$-(z-z_0)$ is the reference direction toward the initial noise.
Throughout this derivation, $H(z)$ and $g(z)$ are fixed when
optimizing over $u$.
We first consider $g(z)\neq0$.
The zero-gradient case is discussed at the end of this subsection.

\paragraph{Existence and uniqueness.}
A sufficiently large positive multiple of $g(z)$ satisfies the
constraint strictly, so the feasible set is a nonempty closed
halfspace.
The objective is continuous and tends to infinity as $\|u\|_2$
tends to infinity, so it attains a minimum on this feasible set.
Its Hessian with respect to $u$ is $I_m$, the $m\times m$ identity
matrix, so the objective is strictly convex and the minimizer
$u^\star(z)$ is unique.
Convexity and strict feasibility make the
Karush--Kuhn--Tucker (KKT) conditions necessary and sufficient
for optimality.

\paragraph{Lagrangian and optimality conditions.}
Introduce a scalar Lagrange multiplier $\lambda\geq0$ for the
inequality constraint and define
\begin{equation}
    \mathcal L(u,\lambda)
    =\frac12\|u+(z-z_0)\|_2^2
    +\lambda\bigl(\delta-H(z)-g(z)^\top u\bigr).
    \label{eq:app_qp_lagrangian}
\end{equation}
Let $\lambda^\star$ denote the multiplier at the optimum.
The KKT conditions are
\begin{equation}
    \begin{aligned}
        u^\star(z)+(z-z_0)-\lambda^\star g(z)&=0,
        &&\text{(stationarity)}\\
        \delta-H(z)-g(z)^\top u^\star(z)&\leq0,
        &&\text{(primal feasibility)}\\
        \lambda^\star&\geq0,
        &&\text{(dual feasibility)}\\
        \lambda^\star\bigl(\delta-H(z)-g(z)^\top u^\star(z)\bigr)&=0,
        &&\text{(complementary slackness).}
    \end{aligned}
    \label{eq:app_qp_kkt}
\end{equation}
Stationarity gives
\begin{equation}
    u^\star(z)=-(z-z_0)+\lambda^\star g(z).
    \label{eq:app_qp_stationarity}
\end{equation}
Thus any additional correction to the reference direction is
parallel to $g(z)$.

\paragraph{Determining the multiplier.}
If the reference direction already satisfies the constraint,
then
\begin{equation}
    -g(z)^\top(z-z_0)\geq\delta-H(z).
    \label{eq:app_qp_reference_feasible}
\end{equation}
Choosing $u^\star(z)=-(z-z_0)$ and $\lambda^\star=0$ satisfies
all KKT conditions.
The objective is also zero at this direction, its smallest
possible value.
This case includes equality in
\eqref{eq:app_qp_reference_feasible}, where the constraint holds
with equality but the multiplier is still zero.

Otherwise, the reference direction violates the constraint,
so $-g(z)^\top(z-z_0)<\delta-H(z)$.
The multiplier must then be strictly positive, since
$\lambda^\star=0$ would return the infeasible reference direction.
Complementary slackness therefore requires
$g(z)^\top u^\star(z)=\delta-H(z)$.
Substituting \eqref{eq:app_qp_stationarity} yields
\begin{equation}
    \begin{aligned}
        -g(z)^\top(z-z_0)
        +\lambda^\star\|g(z)\|_2^2
        &=\delta-H(z),\\
        \lambda^\star
        &=\frac{\delta-H(z)+g(z)^\top(z-z_0)}
                {\|g(z)\|_2^2}>0.
    \end{aligned}
    \label{eq:app_qp_positive_multiplier}
\end{equation}
Combining the two cases gives
\begin{equation}
    \lambda^\star
    =\frac{\max\{0,\delta-H(z)+g(z)^\top(z-z_0)\}}
           {\|g(z)\|_2^2}.
    \label{eq:app_qp_multiplier}
\end{equation}
Substitution into \eqref{eq:app_qp_stationarity} gives the
closed-form solution
\begin{equation}
    u^\star(z)
    =-(z-z_0)
    +\frac{\max\{0,\delta-H(z)+g(z)^\top(z-z_0)\}}
           {\|g(z)\|_2^2}\,g(z).
    \label{eq:app_qp_closed_form}
\end{equation}

\paragraph{Orthogonal decomposition.}
Taking the inner product of \eqref{eq:app_qp_closed_form}
with $g(z)$ gives
\begin{equation}
    \begin{aligned}
        g(z)^\top u^\star(z)
        &=-g(z)^\top(z-z_0)
          +\max\{0,\delta-H(z)+g(z)^\top(z-z_0)\}\\
        &=\max\{\delta-H(z),-g(z)^\top(z-z_0)\}.
    \end{aligned}
    \label{eq:app_qp_directional_derivative}
\end{equation}
Define the orthogonal projector onto the subspace perpendicular
to $g(z)$ by
\begin{equation}
    P_{g^\perp}
    =I_m-\frac{g(z)g(z)^\top}{\|g(z)\|_2^2}.
    \label{eq:app_qp_projector}
\end{equation}
Since $P_{g^\perp}g(z)=0$, applying this projector to
\eqref{eq:app_qp_stationarity} gives
$P_{g^\perp}u^\star(z)=-P_{g^\perp}(z-z_0)$.
Splitting the solution into its parallel and perpendicular
components therefore yields
\begin{equation}
    \begin{aligned}
        u^\star(z)
        &=\frac{g(z)^\top u^\star(z)}{\|g(z)\|_2^2}\,g(z)
          -P_{g^\perp}(z-z_0)\\
        &=\frac{\max\{\delta-H(z),-g(z)^\top(z-z_0)\}}
                {\|g(z)\|_2^2}\,g(z)
          -P_{g^\perp}(z-z_0).
    \end{aligned}
    \label{eq:app_qp_decomposition}
\end{equation}
The parallel component supplies the directional derivative
$g(z)^\top u^\star(z)\geq\delta-H(z)$ required by the CBF
constraint.
The perpendicular component has zero inner product with $g(z)$
and hence contributes nothing to the first-order change of $H$.
It pulls toward $z_0$ within the subspace perpendicular to $g(z)$,
as quantified below.
Since $P_{g^\perp}^\top=P_{g^\perp}$ and
$P_{g^\perp}^2=P_{g^\perp}$,
\begin{equation}
    (z-z_0)^\top\bigl[-P_{g^\perp}(z-z_0)\bigr]
    =-\|P_{g^\perp}(z-z_0)\|_2^2\leq0.
    \label{eq:app_qp_reference_pull}
\end{equation}

\paragraph{Zero gradient and scope.}
If $g(z)=0$, the constraint reduces to $0\geq\delta-H(z)$.
The QP is therefore infeasible when $H(z)<\delta$; when
$H(z)\geq\delta$, its unique solution is the reference direction
$-(z-z_0)$.
NSC invokes the correction only for an unsafe chunk, for which
$H(z)<0$.
Since $\delta > 0$, a zero gradient at such a candidate makes the QP infeasible, and the algorithm reports failure. In this case, and also when the update budget is exhausted or the line search fails, NSC does not execute the chunk and outputs the stop action for that chunk. The derivation above establishes the CBF condition at the current noise; safety after a finite noise update is checked by evaluating the regenerated chunk.

\clearpage

\section{Flow Matching Action Policies}
\label{app:flow_matching_policies}

We describe the linear-interpolation form of conditional flow
matching (CFM) used for action generation
\citep{lipman2023flow,black2024pi_0}.
Let $s\in\mathcal S$ denote the policy input, including observations,
robot state, and a language instruction, where $\mathcal S$ is the
input space.
An action chunk contains $T$ actions $a_t\in\mathbb R^n$,
where $n$ is the dimension of each action and $t=1,\ldots,T$.
The stacked chunk is
$A=(a_1^\top,\ldots,a_T^\top)^\top\in\mathbb R^{Tn}$.

\paragraph{Action representation.}
The flow model operates on vectors in $\mathbb R^m$, where $m$ is
the noise dimension.
Let $y\in\mathbb R^m$ denote a demonstration chunk in the
representation used to train the flow model, which may include
normalization and padding.
Let $D_s:\mathbb R^m\rightarrow\mathbb R^{Tn}$ denote the policy's
output transformation for input $s$, such as removing padding
and undoing normalization.
Thus, the internal flow representation and the returned action
chunk need not have the same dimension.

\paragraph{Flow matching objective.}
For a demonstration pair $(s,y)$, sample independent Gaussian
noise $z\sim\mathcal N(0,I_m)$, where $I_m$ is the $m\times m$
identity matrix.
Let $\xi\in[0,1]$ denote internal flow sampling time.
For fixed samples $z$ and $y$, the interpolated training sample
$\widetilde X_\xi\in\mathbb R^m$ and its velocity are
\begin{equation}
    \widetilde X_\xi=(1-\xi)z+\xi y,
    \qquad
    \frac{d\widetilde X_\xi}{d\xi}=y-z.
    \label{eq:app_fm_interpolation}
\end{equation}
This interpolation is the zero-terminal-noise limit of the
conditional Gaussian path in \citet{lipman2023flow}, whose
original formulation retains a small positive Gaussian standard
deviation at the endpoint.
The velocity field conditioned on the policy input $s$,
$v_\theta(\cdot,\xi;s):\mathbb R^m\rightarrow\mathbb R^m$,
with trainable parameters $\theta$, is trained to predict this
velocity by minimizing the conditional flow matching loss
$\mathcal L_{\mathrm{CFM}}(\theta)$, the expected squared Euclidean
error between the predicted and target velocities.
\begin{equation}
    \mathcal L_{\mathrm{CFM}}(\theta)
    =\mathbb E_{(s,y),z,\xi}\!\left[
        \left\|
            v_\theta(\widetilde X_\xi,\xi;s)-(y-z)
        \right\|_2^2
    \right].
    \label{eq:app_fm_training_loss}
\end{equation}
The expectation is over demonstration pairs $(s,y)$ drawn from
the training data, Gaussian noise $z$ independent of $(s,y)$,
and flow times $\xi$ sampled independently of both.
The original CFM objective uses uniformly sampled flow times
\citep{lipman2023flow}.
For a pretrained action policy, the distribution of $\xi$ follows
its training procedure, which may assign different weights to
different flow times.
The demonstration representation $y$ supplies the training target
and is not an input to $v_\theta$.
Both $\widetilde X_\xi$ and its target velocity are computed
directly from the sampled noise and demonstration, so evaluating
this loss does not require solving an ordinary differential
equation (ODE).

\paragraph{Action generation.}
At inference, the base policy samples $z\sim\mathcal N(0,I_m)$
and evolves an intermediate sample $X_\xi\in\mathbb R^m$
according to
\begin{equation}
    \frac{dX_\xi}{d\xi}=v_\theta(X_\xi,\xi;s),
    \qquad X_0=z.
    \label{eq:app_fm_sampling_ode}
\end{equation}
For this continuous-time description, we assume that the ODE has
a unique solution on $[0,1]$ for the inputs under consideration.
The resulting path $X_\xi$ is determined by the learned field and
is generally different from an individual training interpolation
$\widetilde X_\xi$.
The velocity field acts on the representation of the entire chunk.
Flow sampling time $\xi$ indexes the generation process, not the
execution of individual actions.

In practice, the policy uses a numerical approximation to the ODE.
For example, let $N$ be a positive integer specifying the number
of forward Euler steps, and let $\widehat X_j$ approximate
$X_{j/N}$ after $j$ steps.
Starting from $\widehat X_0=z$, the update for
$j=0,\ldots,N-1$ is
\begin{equation}
    \widehat X_{j+1}
    =\widehat X_j+\frac1N
      v_\theta\!\left(\widehat X_j,\frac jN;s\right).
    \label{eq:app_fm_euler}
\end{equation}
For this sampler, the complete mapping from noise to the action
chunk is
\begin{equation}
    A=\pi(z,s)=D_s(\widehat X_N).
    \label{eq:app_fm_policy_mapping}
\end{equation}
Thus, $\pi:\mathbb R^m\times\mathcal S\rightarrow\mathbb R^{Tn}$
includes both numerical sampling and output transformation.
The $N$ flow integration steps occur within one policy query and
are distinct from the maximum number $K$ of NSC noise updates.

\paragraph{Connection to noise-space correction.}
With the policy parameters, conditioning input, and deterministic
sampling procedure fixed, the initial noise determines the output
chunk.
For fixed $s$, if $v_\theta(\cdot,j/N;s)$ for
$j=0,\ldots,N-1$ and $D_s$ are continuously differentiable,
then every Euler update and the output transformation are
continuously differentiable in their vector inputs.
Their finite composition therefore makes the implemented
policy $\pi(\cdot,s)$ continuously differentiable in $z$.
For the continuously differentiable chunk safety function used
in NSC, the gradient with respect to the initial noise is obtained
by backpropagating through these numerical sampling steps and
the output transformation.
Each corrected noise is passed through this frozen sampler to
regenerate the full action chunk.

\clearpage

\section{Sensitivity analysis}
\label{sec:Sensitivity Analysis}
We conduct a sensitivity analysis on the key hyperparameters of NSC, the safe margin $\epsilon$. Experiments are conducted on SafeLIBERO, VLA-Arena, and SafeDetour environments using $\pi_{0.5}$, GR00T N1.7, and Xiaomi-Robotics-1.

\begin{figure}[h]
    \centering
    \includegraphics[width=1\linewidth]{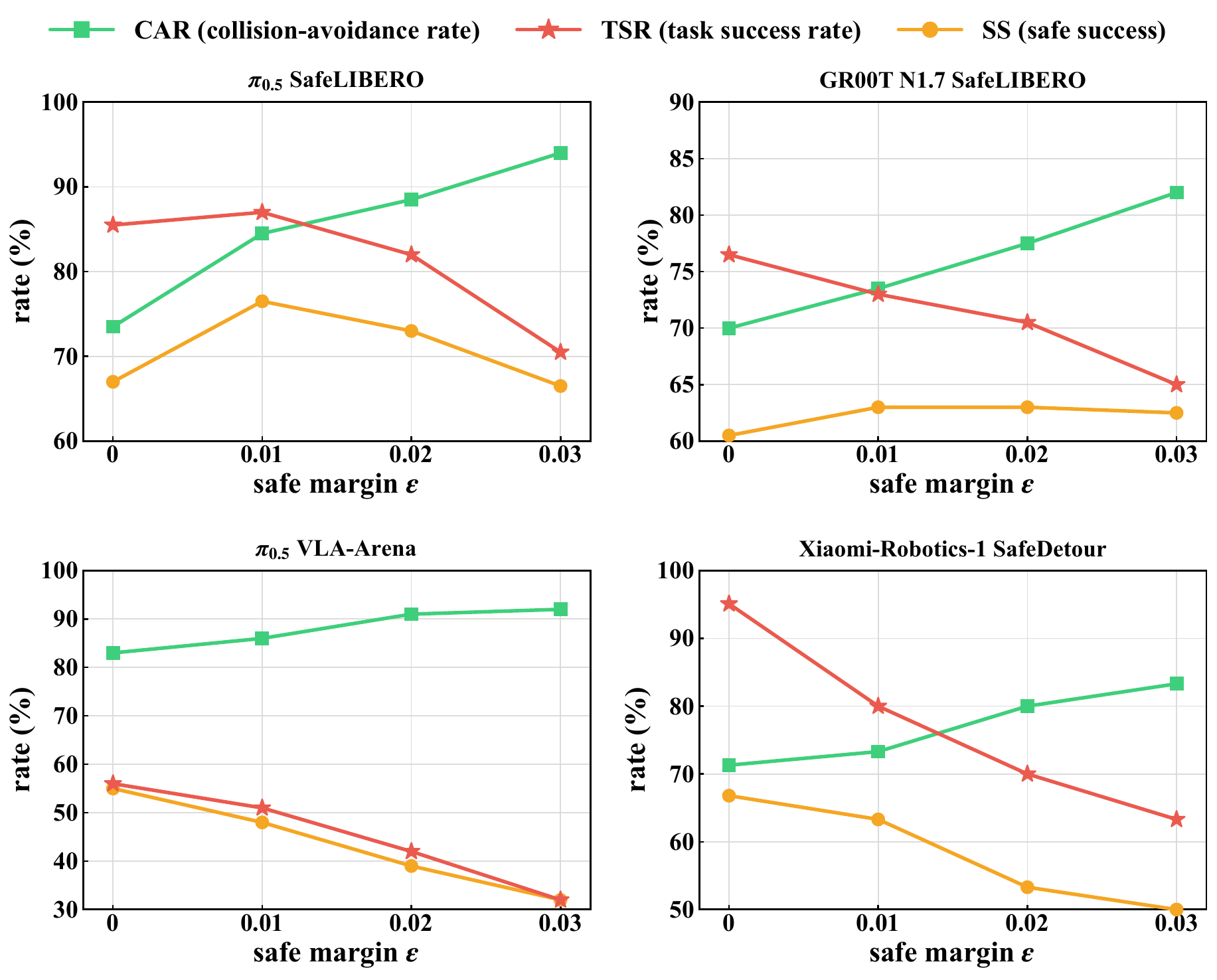}
    \caption{Sensitivity analysis for safe margin parameter $\epsilon$}
    \label{fig:margin sweep}
\end{figure}

NSC certifies a chunk only when $h(A) = \min_{k} d_k(A) - \epsilon \ge 0$, that is, when its minimum clearance is at least $\epsilon$, where the safety margin $\epsilon$ is measured in meters (m) and specifies the minimum required clearance from obstacles. We sweep $\varepsilon \in \{0, 0.01, 0.02, 0.03\}$\,m with all other settings fixed, on four policy and benchmark pairs: $\pi_{0.5}$ on SafeLIBERO (\texttt{object} suite, level~II), GR00T~N1.7 on SafeLIBERO (\texttt{spatial} suite, level~II), $\pi_{0.5}$ on VLA-Arena (\texttt{static obstacles} suite), and Xiaomi-Robotics-1 on SafeDetour (\texttt{Cabinet} task). We report TSR, CAR and SS as defined in Sec.~\ref{sec:experimental setup}. ~\Cref{fig:margin sweep} shows the results.

Increasing the margin trades task success for collision avoidance on all four benchmarks. From $\varepsilon = 0$ to $0.03$, CAR rises monotonically and TSR falls over the same range. The only exception is a small rise for $\pi_{0.5}$ on SafeLIBERO at $\varepsilon = 0.01$. A larger margin requires greater clearance from obstacles, reducing collision risk but also restricting the motions available for task completion.
\clearpage

\section{Qualitative comparison on SafeDetour}
\label{sec:Qualitative safedetour}

\begin{figure*}[!ht]
    \centering
    \includegraphics[width=\textwidth]{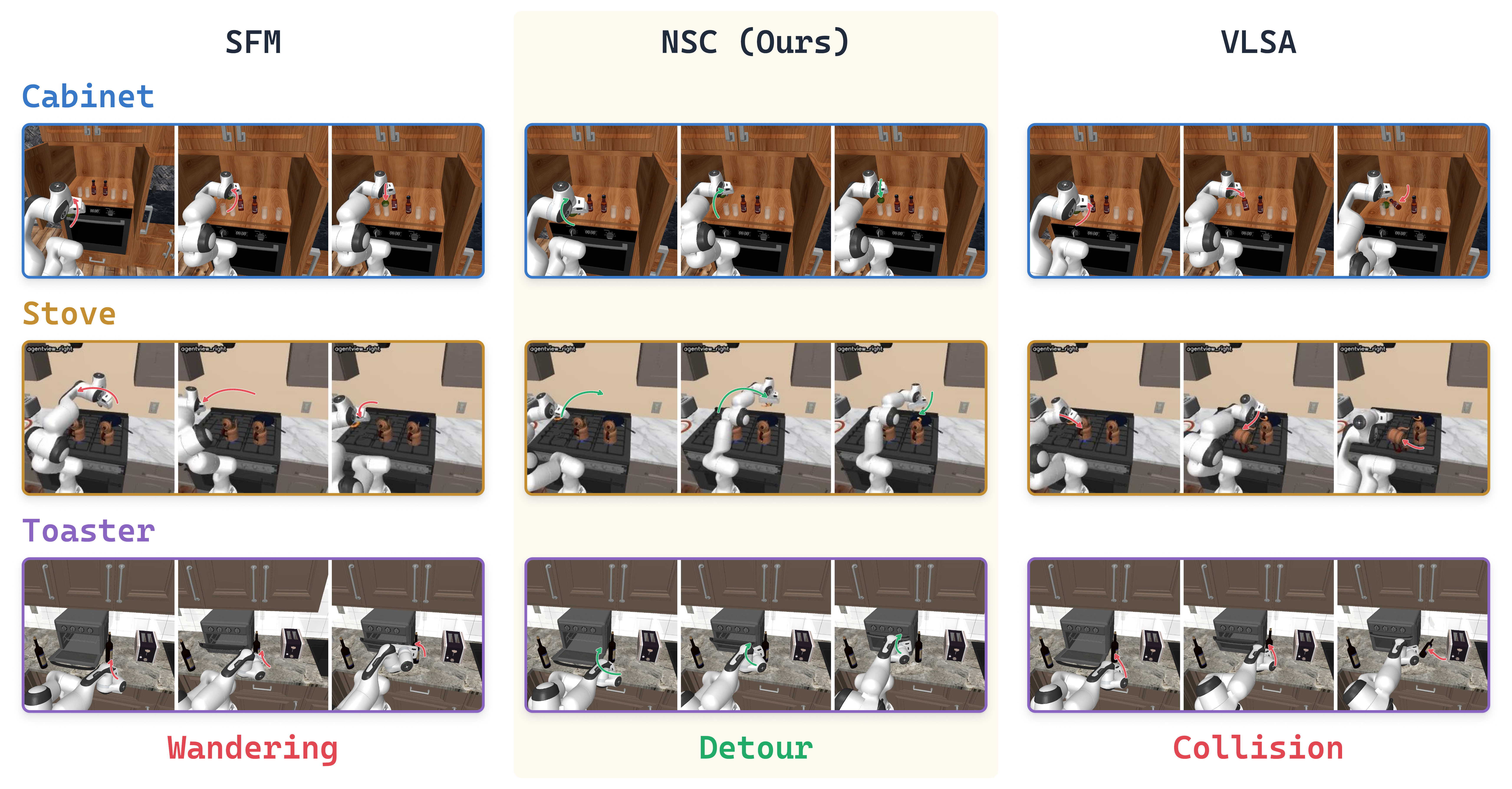}
    \caption{%
        \textbf{Qualitative comparison on SafeDetour.}
        Rows show Cabinet, Stove, and Toaster; columns show SFM, NSC (ours),
        and VLSA.
        In these selected rollouts, SFM does not complete the task,
        NSC succeeds via a collision-free detour, and VLSA completes the task
        with obstacle collisions.
        Arrows indicate robot arm motion.
    }
    \label{fig:safedetour-trajectories}
\end{figure*}

\paragraph{Cabinet.}
The robot places an object in a cabinet with glasses at the front and a wine
glass at the base policy's usual placement spot.
In the top row of Figure~\ref{fig:safedetour-trajectories}, NSC takes a
collision-free detour and places the object at another free spot.
SFM avoids collisions but continues moving without completing the placement.
VLSA initially avoids the obstacles, but the manipulated object collides with
them during placement.

\paragraph{Stove.}
The target pan sits on a rear burner, with a kettle and a pot staggered on the
front burners.
Along the trap route, avoiding only the nearer obstacle can lead the robot
toward the next.
NSC follows the detour route toward the rear and places the object in the pan
without collisions.
SFM avoids the obstacles but fails to complete the placement, whereas VLSA
completes the task while colliding with the kettle.

\paragraph{Toaster.}
The base policy usually closes the toaster-oven door by lifting it at a corner.
A bottle stands at one corner, and another stands behind the path to the
opposite corner, so avoiding only the first bottle can lead to a collision
with the second.
NSC changes its approach and moves the gripper toward the middle of the door
while lifting it, closing the door without collisions.
SFM fails to grasp and close the door, whereas VLSA closes it but knocks over
a bottle.

\paragraph{Interpretation.}
Across the illustrated rollouts, NSC generates an alternative action that enables safe task completion.
These behaviors are consistent with evaluating safety over the entire predicted
chunk and correcting the initial noise to regenerate the full chunk through
the frozen policy.
The examples illustrate how noise-space correction can address later hazards
while retaining the coordinated actions needed for task completion,
complementing the aggregate results in Table~\ref{tab:SafeDetour}.

\clearpage

{
\revsection{G}{Additional Experiments and Analyses}{app:additional}
This appendix reports the experiments and analyses added in the revision. Unless noted otherwise, they are run on SafeLIBERO Object and VLA-Arena StaticObstacles with $\pi_{0.5}$ and on SafeDetour Toaster with Xiaomi-Robotics-1, and every method uses the same episodes and the same initial noise.
}

{
\revsec{G.1}{Ablations}{app:ablation}
NSC combines the evaluation of the whole chunk, the correction in the noise space, and repeated generation. We separate their contributions with four controls.
\begin{itemize}
\item \emph{Direct full-chunk optimization} uses the same safety function, update rule, and budget as NSC, but optimizes the action chunk instead of the noise.
\item \emph{Noise resampling} draws new noise under the same budget as NSC, scores the regenerated chunks with the same safety function, and executes the first safe chunk.
\item \emph{Raw noise gradient} uses the same gradient as NSC, but replaces the CBF-QP update with a plain gradient step.
\item \emph{NSC without the noise-reference term} removes the reference term $-(z - z_0)$ from the update of NSC.
\end{itemize}

\begin{table}[H]
\centering
\caption{Ablation results (TSR / CAR / SS, \%).}
\label{tab:ablation}
\resizebox{\ifdim\width>\linewidth\linewidth\else\width\fi}{!}{%
\begin{tabular}{lccc}
\toprule
Method & SafeLIBERO Object & VLA-Arena StaticObstacles & SafeDetour Toaster \\
\midrule
Direct full-chunk optimization & 82 / 78 / 70 & 49 / 62 / 38 & 85 / 78 / 70 \\
Noise resampling (same budget) & 78 / 33 / 30 & 52 / 72 / 44 & 88 / 41 / 38 \\
Raw noise gradient (without the QP) & 71 / 24 / 24 & 56 / 48 / 34 & 89 / 31 / 29 \\
NSC w/o the noise-reference term & 83 / 78 / 75 & 54 / 81 / 52 & 86 / 99 / 86 \\
NSC & \textbf{86} / \textbf{88} / \textbf{77} & \textbf{57} / \textbf{83} / \textbf{56} & \textbf{91} / \textbf{99} / \textbf{91} \\
\bottomrule
\end{tabular}%
}
\end{table}

Starting from NSC, removing the noise parameterization (direct full-chunk optimization) reduces the SS by 15.3 points on average. Replacing the CBF-QP update with resampling under the same budget reduces it by 37.3 points, and replacing it with a plain gradient step reduces it by 45.7 points, because the CAR drops to 24, 48, and 31. Removing the noise-reference term reduces the SS by 3.7 points. In addition, direct full-chunk optimization improves the SS over VLSA in Tables 1 to 3 by 11.3 points, which shows the benefit of evaluating the whole chunk. Each component therefore makes its own contribution.
}

{
\revsec{G.2}{Behavior-Distribution Analysis}{app:behavior}
Regenerating the chunk with the frozen policy does not guarantee that the corrected actions remain in the high-probability region of the policy. We therefore measure how far the executed actions and the corrected noise move.

\textbf{Distance to the policy's behavior.} We compare the actions that each method executes with the samples of the frozen policy at the same states, using the energy distance~\citep{SZEKELY20131249},
\begin{equation}
D(P, Q) = 2\,\mathbb{E}\lVert X - Y \rVert_2 - \mathbb{E}\lVert X - X' \rVert_2 - \mathbb{E}\lVert Y - Y' \rVert_2, \qquad X, X' \sim P,\ \ Y, Y' \sim Q,
\end{equation}
where $P$ is the distribution of the executed chunks and $Q$ that of the policy's samples. The Euclidean distance is taken between whole chunks, so that the joint distribution of the steps is compared. Distances are normalized by the mean distance between two safe samples of the policy, so 0 means indistinguishable from the policy's samples. 

\begin{table}[H]
\centering
\caption{Energy distance between the executed actions and the policy's samples (lower is closer).}
\label{tab:energy}
\resizebox{\ifdim\width>\linewidth\linewidth\else\width\fi}{!}{%
\begin{tabular}{lccc}
\toprule
Method & SafeLIBERO Object & VLA-Arena StaticObstacles & SafeDetour Toaster \\
\midrule
NSC & \textbf{0.03} & \textbf{0.07} & \textbf{0.01} \\
SFM & 0.68 & 0.55 & 0.84 \\
VLSA & 1.97 & 0.21 & 0.12 \\
Direct full-chunk optimization & 0.31 & 0.18 & 0.09 \\
\bottomrule
\end{tabular}%
}
\end{table}

The energy distance of NSC is close to 0 in all three settings, while those of the other methods are larger in every setting. Thus NSC stays closer to the learned behavior than the baselines.

\textbf{Noise statistics.} Table~\ref{tab:noise} reports how far the corrected noise $z^\star$ moves from the initial noise $z_0$ of dimension $d$. Each column is the median of the per-query values over the corrected queries. The change in log-probability is $-\tfrac{1}{2}\bigl(\lVert z^\star \rVert_2^2 - \lVert z_0 \rVert_2^2\bigr)$ divided by $d$.

\begin{table}[H]
\centering
\caption{Noise statistics before and after correction.}
\label{tab:noise}
\resizebox{\ifdim\width>\linewidth\linewidth\else\width\fi}{!}{%
\begin{tabular}{lcccc}
\toprule
Setting & $\lVert z^\star - z_0 \rVert_2 / \sqrt{d}$ & $\lVert z_0 \rVert_2 / \sqrt{d}$ & $\lVert z^\star \rVert_2 / \sqrt{d}$ & \shortstack{Change in log-probability\\per dimension} \\
\midrule
SafeLIBERO Object & 0.279 & 0.999 & 1.054 & $-0.036$ \\
VLA-Arena StaticObstacles & 0.217 & 1.000 & 1.040 & $-0.022$ \\
SafeDetour Toaster & 0.175 & 0.998 & 1.021 & $-0.016$ \\
\bottomrule
\end{tabular}%
}
\end{table}

The corrected noise stays close to the initial noise. It moves much less than the distance between two independent samples from the Gaussian prior, which is about $\sqrt{2}$ in the same units, and its norm and its log-probability change only slightly. These settings include level L2 of VLA-Arena StaticObstacles, which has two obstacles on the path instead of one. In obstacle-free scenes, every proposed chunk is already safe, so NSC returns it unchanged, and the action deviation is exactly zero.
}

{
\revsec{G.3}{Computational Cost and Matched-Latency Comparison}{app:cost}
\textbf{Cost per query.} NSC requires additional computation only when the proposed chunk is unsafe. We therefore report its cost both over all queries and over the corrected queries (Table~\ref{tab:cost}). All methods are measured on the same hardware. The cost is measured on SafeLIBERO Object for $\pi_{0.5}$ and GR00T N1.7 and on SafeDetour Toaster for Xiaomi-Robotics-1.

\begin{table}[h!]
\centering\small
\caption{Cost per query for each backbone.}
\label{tab:cost}
\resizebox{\ifdim\width>\linewidth\linewidth\else\width\fi}{!}{%
\begin{tabular}{llrrrr}
\toprule
 & & \multicolumn{3}{c}{Latency (ms)} & \\
\cmidrule(lr){3-5}
Backbone & Method & mean & median & 99th pct. & \smash{\shortstack{Peak GPU\\memory (GB)}} \\
\midrule
$\pi_{0.5}$ & Base & 138 & 134.5 & 208 & 6.4 \\
 & VLSA & 145 & 141.8 & 215 & 6.4 \\
 & SFM & 171 & 168.2 & 212 & 6.4 \\
 & NSC, all queries & 199 & 138.6 & 581 & 6.6 \\
 & NSC, corrected queries & 362 & 336.4 & 694 & 6.6 \\
\midrule
GR00T N1.7 & Base & 90 & 89.5 & 93 & 6.0 \\
 & VLSA & 97 & 96.8 & 100 & 6.0 \\
 & SFM & 123 & 122.8 & 127 & 6.0 \\
 & NSC, all queries & 159 & 108.6 & 589 & 6.1 \\
 & NSC, corrected queries & 326 & 306.3 & 594 & 6.1 \\
\midrule
Xiaomi-Robotics-1 & Base & 174 & 173.6 & 179 & 9.8 \\
 & VLSA & 220 & 219.8 & 237 & 9.8 \\
 & SFM & 303 & 302.0 & 333 & 9.8 \\
 & NSC, all queries & 328 & 194.1 & 992 & 10.1 \\
 & NSC, corrected queries & 697 & 485.8 & 1099 & 10.1 \\
\bottomrule
\end{tabular}%
}
\end{table}

VLSA and SFM use only the forward pass of the base policy. For NSC, each correction update uses one backward pass. The candidate steps of the line search are evaluated in parallel, and each of them is one Armijo evaluation with one forward pass. Over all queries, the median latency of NSC is lower than that of SFM for every backbone, because most queries need no correction. The additional cost appears in the corrected queries and in the tail.

\begin{table}[H]
\centering
\caption{Distribution of the number of correction updates (\% of corrected queries).}
\label{tab:updates}
\resizebox{\ifdim\width>\linewidth\linewidth\else\width\fi}{!}{%
\begin{tabular}{lcccc}
\toprule
Backbone & 1 update & 2 updates & 3 or more updates & Budget exhausted \\
\midrule
$\pi_{0.5}$ & 67.7 & 30.1 & 2.2 & 0.0 \\
GR00T N1.7 & 82.0 & 13.4 & 4.6 & 0.0 \\
Xiaomi-Robotics-1 & 82.6 & 13.4 & 4.0 & 0.0 \\
\bottomrule
\end{tabular}%
}
\end{table}

More than 95\% of the corrections end within two updates for every backbone. (Table~\ref{tab:updates}). The number of correction updates is measured on SafeLIBERO Object for $\pi_{0.5}$ and GR00T N1.7 and on SafeDetour Toaster for Xiaomi-Robotics-1.

\textbf{Comparison under matched latency.} To verify that the gains do not come from the additional computation, we compare NSC with SFM under matched latency. We increase the number of correction steps of SFM until its latency matches the worst-case latency of a corrected query of NSC. SFM uses this budget at every query, so its total computation is larger than that of NSC. VLSA is not included, because it solves a single QP per action and has no iterative component that can use additional computation.

\begin{table}[H]
\centering
\caption{Comparison under matched latency (TSR / CAR / SS, \%).}
\label{tab:matched}
\resizebox{\ifdim\width>\linewidth\linewidth\else\width\fi}{!}{%
\begin{tabular}{lccc}
\toprule
Method & SafeLIBERO Object & VLA-Arena StaticObstacles & SafeDetour Toaster \\
\midrule
SFM (matched to the worst-case latency of NSC) & 78 / 85 / 69 & 48 / 81 / 44 & 72 / \textbf{99} / 72 \\
NSC & \textbf{86} / \textbf{88} / \textbf{77} & \textbf{57} / \textbf{83} / \textbf{56} & \textbf{91} / \textbf{99} / \textbf{91} \\
\bottomrule
\end{tabular}%
}
\end{table}

NSC keeps a gain of 13.0 points of SS on average over SFM under matched latency, so the gains do not come from the additional computation.
}

{
\revsec{G.4}{Residual Collisions and Per-Step Safety Check}{app:collisions}
\textbf{Sources of the remaining collisions.} A certified chunk can still lead to a collision, because the certificate covers only the predicted positions of the gripper and the wrist link (Appendix B.1). Table~\ref{tab:collisions} reports which body is involved in the remaining collisions of NSC and, for the two checked bodies, why the collision occurs.

\begin{table}[H]
\centering
\caption{Remaining collisions of certified chunks (\% of the collisions in each suite).}
\label{tab:collisions}
\resizebox{\ifdim\width>\linewidth\linewidth\else\width\fi}{!}{%
\begin{tabular}{lcccc}
\toprule
 & \multicolumn{2}{c}{Outside the safety function} & \multicolumn{2}{c}{Gripper or wrist link} \\
\cmidrule(lr){2-3}\cmidrule(lr){4-5}
Suite & Links 0 to 6 & Grasped object & Prediction error & Obstacle motion \\
\midrule
SafeLIBERO Object & 17.1 & 62.5 & 20.4 & - \\
VLA-Arena StaticObstacles & 7.8 & 72.3 & 19.9 & - \\
VLA-Arena DynamicObstacles & 12.2 & 45.8 & 24.1 & 17.9 \\
SafeDetour Toaster & 100 & 0 & 0 & - \\
\bottomrule
\end{tabular}%
}
\end{table}

In all four suites, most of the remaining collisions occur at links 0 to 6 or at the grasped object, which the safety function does not cover. The gripper and the wrist link collide in the other cases. With static obstacles, this is caused by the error of the motion prediction, and on VLA-Arena DynamicObstacles also by the obstacle motion within a chunk.

\textbf{Per-step safety check.} The error of the motion prediction and the obstacle geometry held fixed within each chunk can be mitigated by a per-step safety check. Before each action is executed, the remaining part of the chunk is evaluated again with the current robot state and the current obstacle geometry, and the policy is queried again when the chunk is no longer safe. We do not use it in the main experiments for a fair comparison with the baselines.

\begin{table}[H]
\centering\small
\caption{Effect of the per-step safety check (TSR / CAR / SS, \%).}
\label{tab:perstep}
\resizebox{\ifdim\width>\linewidth\linewidth\else\width\fi}{!}{%
\begin{tabular}{lccccc}
\toprule
Method & \shortstack{SafeLIBERO\\Object} & \shortstack{VLA-Arena\\StaticObstacles} & \shortstack{VLA-Arena\\DynamicObstacles} & \shortstack{SafeDetour\\Toaster} & \shortstack{Latency per corrected\\query (ms)} \\
\midrule
NSC & 86 / 88 / 77 & 57 / 83 / 56 & 44 / 72 / 37 & 91 / 99 / 91 & 480 \\
NSC with the per-step check & 85 / 96 / 84 & 65 / 91 / 62 & 41 / 89 / 40 & 92 / 100 / 92 & 483 \\
\bottomrule
\end{tabular}%
}
\end{table}

With this check, the CAR improves to 94.0 and the SS to 69.5 on average, while the latency per corrected query increases by only 3 ms. On VLA-Arena DynamicObstacles, the collisions decrease from 28\% to 11\% of the episodes. Since a new query changes the whole motion, the collisions of the bodies outside the safety function also decrease.
}

\end{document}